%% file: main.tex
\documentclass[11pt]{article}

\usepackage[T1]{fontenc}
\usepackage[utf8]{inputenc}
\usepackage{lmodern}
\usepackage[margin=1in]{geometry}
\usepackage{amsmath}
\usepackage{booktabs}
\usepackage{array}
\usepackage{url}
\usepackage[numbers,sort&compress]{natbib}
\usepackage[hidelinks]{hyperref}
\usepackage[font=small,labelfont=bf,skip=8pt]{caption}
\usepackage{flafter}
\usepackage{ragged2e}
\usepackage{tikz}
\usetikzlibrary{arrows.meta,positioning,fit,calc}
\newcolumntype{P}[1]{>{\RaggedRight\arraybackslash}p{#1}}


\title{Lossless Is Not a Benchmark Score: An Occurrence Contract and Storage Audit for Agent Memory}
\author{Andrew Ryan\\ ElectricSheep}
\date{15 December 2026}

\begin{document}

\maketitle

\begin{abstract}
\input{sec0-abstract}
\end{abstract}

\input{sec1-intro}

\input{sec2-background}

\input{sec3-contract}

\input{sec4-system}

\input{sec5-evidence}

\input{sec6-benchmarks}
\input{sec7-lessons}
\input{sec8-limitations}
\input{sec9-conclusion}
\input{statements}

\bibliographystyle{plainnat}
\begingroup\small
\bibliography{refs}
\endgroup

\clearpage
\appendix
\input{appA-attribution}

\input{appB-releases}

\input{appC-traces}

\input{appD-benchmarks}
\clearpage
\input{appE-audit}

\end{document}

%% file: sec0-abstract.tex
A memory plugin inside another agent's harness does not own the transcript: the host replays, retries, merges and restarts it.
How can such a plugin show that it loses no message and stores no silent copy? Our answer: against a definition of one message occurrence and an audit of its store against the host's transcript.
We give both for LCM-X, our Lossless Context Management (LCM) plugin for Hermes Agent, through v0.30.4.
We state the retention half of losslessness as an occurrence contract: each occurrence in the host's transcript is stored, a replay creates none, and doubt favours a marked copy; some cases stay open. Against a stub host, its cases reproduced one known shipped loss: a changed reply without timestamp or message id was not stored. In twelve chats on a real gateway, every final-transcript row had a stored match, but retries, undos and outside deliveries often left visible second copies.
A storage audit of v0.30.4 and v0.30.3 printed FAIL on 3 and 2 pairs of rows; a later hand check explained all five, and a log check found a distinct stored match for each of the 932 prompts sent per version in 938 calls.
LCM-X's leaderboard rows cannot stand in for that audit: these v0.28.0-era rows ran no compaction and no host ingest path, and test full-text plus vector retrieval over raw messages and a 1,200-character prefix of each session, not LCM. Among reproduced scores, they placed second of 13 on LongMemEval (used in development), led OmniMemEval BEAM by 1.08 and 3.57 points whose uncertainty these data cannot estimate, and placed fifth to eighth on three others; with platform-side answering and scoring and a disclosed local embedder, they placed fourth of 20 and 65th of 89 on two AML Cycle 2 boards.
Such scores need care: a text matcher found none of one PersonaMem-v2 category's 509 dev gold turns in the delivered context, and only one is verbatim in the ingested 32k histories.

%% file: sec1-intro.tex
\section{Introduction}
\label{sec:intro}

A memory plugin inside another agent's harness does not own the transcript.
The host hands the plugin its whole view each turn, and it replays, retries, merges and restarts.
So for every row it is shown, the plugin must decide whether the row is new or one it already holds: a wrong ``already held'' loses a message, and a wrong ``new'' stores it twice.
For such a plugin, retention is itself a source of defects.

The LCM paper argues that the effective context window is the main bottleneck for long-horizon agentic tasks \cite[p.~1]{ehrlich2026lcm}.
Its answer, Lossless Context Management (LCM), is designed to keep every message verbatim in an immutable store and to assemble each turn's context from recent raw messages and the nodes of a summary DAG whose pointers lead back to the originals \cite[pp.~1--2]{ehrlich2026lcm}.
In the LCM paper, ``lossless'' means that every message is retained verbatim and stays reachable \cite[p.~2]{ehrlich2026lcm}.
LCM-X brings that design to Hermes Agent as a plugin.
Its history includes a repeated message that was not stored again, a summary carrier stored twice, and, in v0.30.0 and v0.30.1, a reply counted as stored but never stored after the host merged two user messages.
The v0.30.2 fix prefers a possible second copy to a possible loss.

The leaderboard rows that carry LCM-X's name do not settle this. They came from an adapter that writes the store directly, with no host: it runs no compaction and no host ingest path, so these cases never arise in them (Section~\ref{sec:benchmarks}).
Our claim is that a plugin inside another agent's harness can claim the retention half of losslessness only against a definition of one message occurrence and an audit of its store against the host's transcript. This report gives both for LCM-X, reports what they found, and shows what its leaderboard rows tested instead and what it takes to read such rows. The contract covers retention; reachability is outside it (Section~\ref{sec:contract}).
In short: v0.30.4 still ships known loss shapes, one of which our traces reproduced, and a tracked class of visible second copies; the storage audit of v0.30.4 and v0.30.3 failed as run on five pairs of rows (three and two), each a paste to which the host had appended its own text, while every prompt the driver sent had a distinct stored match; and the leaderboard rows tested retrieval over raw messages, not LCM.
The report makes four contributions.

\begin{enumerate}
\item \textbf{A definition: the occurrence contract (Section~\ref{sec:contract}).}
It defines one occurrence of a message, replays, visible and silent copies and the acknowledgement boundary, and marks the cases our sources leave open.

\item \textbf{Evidence on a shipped release, by class (Section~\ref{sec:evidence}).}
We separate traces of the contract's cases, seed-regression tests, property-based state machines, release procedures and storage audits, and say what each can show.
On v0.30.4 against a stub host, the cases reproduced one loss that the design document states and an open issue tracks: a reply that had changed and arrived without a timestamp was not stored (\#7; numbers written \#N are issues and pull requests of the LCM-X repository~\cite{lcmx2026repo} unless another repository is named).
In twelve short scripted text chats on a real gateway, with a scripted local stand-in for the model, every row of the final host transcript had a stored match, four of them inside a joined row, and seven of the nine chats with a retry, an undo or an outside delivery held visible second copies of earlier replies, a class the project already tracks (\#1674; Section~\ref{sec:evidence-traces}).
A storage audit of v0.30.4 and v0.30.3 printed FAIL on 3 and 2 pairs of rows; a later hand check explained all five, and a log check found a distinct stored match for each of the 932 prompts sent per version in 938 calls (Section~\ref{sec:evidence-audit}). The audit's code is public in the LCM-X repository~\cite{lcmx2026repo} (\texttt{bench/instruments/gate\_kit} at commit 319144b2), and its records are in the ancillary folder anc/audit-v0.30.4/.
For 447 of those prompts per version, which repeat a text sent earlier in the same conversation, the check cannot exclude a substituted copy, and each version had one counted run.
In each failing pair the driver sent one long paste once, the host kept that paste with its own to-do snapshot appended, and the store kept the paste alone at the same timestamp: a literal comparison reports one missing row and one silent extra copy, and a comparison with what was sent reports one prompt stored once.

\item \textbf{What the leaderboard rows tested (Section~\ref{sec:benchmarks}).}
The OmniMemEval adapter \cite{lcmx2026omnimemevaladapter}, also used for AML, stores raw messages and, as its only summary, the first 1,200 characters of each session, and searches them by fused full-text and vector retrieval.
The leaderboard rows therefore test that retrieval treatment, not LCM's summary DAG (Section~\ref{sec:benchmarks}). As scores obtained through that adapter, they stand as follows.
The contributor-run OmniMemEval rows on v0.28.0-rc1 (BEAM 10M on v0.28.0) \cite{memtensor2026omnimemevalresults} stand as the upstream page reproduces them (Table~\ref{tab:omnimemeval}): two BEAM leads whose uncertainty these data cannot estimate, a second place on LongMemEval, which was also used in development, and fifth to eighth places on three others.
On AML Cycle 2, the platform runs answering and scoring \cite{aml2026docs}, and our entries used a local embedder disclosed to AML as a deviation (Appendix~\ref{app:benchmarks}).
There, v0.28.0-based entries rank fourth of 20 on the Open-source Methods Coding board and 65th of 89 on the Open-source Methods Textual board \cite{aml2026cycle2results}.

\item \textbf{For reading benchmark rows: an evidence-delivery metric and measurement lessons (Section~\ref{sec:lessons}).}
The metric counts the gold evidence turns whose text is matched in the answerer's context within a token budget, with no reader or judge.
Of the 509 \texttt{sensitive\_info} gold turns in the PersonaMem-v2 dev split, none matched the delivered context at 16k and one had a verbatim match in the ingested 32k histories (Section~\ref{sec:lessons-data}).
Four rerun pairs that the project's notes record as identical code flipped 3.5--4.1\% of per-question outcomes, a property of those pipelines and not a noise floor of memory benchmarks (Section~\ref{sec:lessons-placebo}).
\end{enumerate}

LCM-X continues the hermes-lcm repository \cite{schoettler2026hermes}, which brought LCM to Hermes Agent after lossless-claw implemented it for OpenClaw \cite{martianengineering2026lossless}; Section~\ref{sec:lineage} gives the lineage and Appendix~\ref{app:attribution} the attribution of features.

\paragraph{Scope.}
\phantomsection\label{box:scope}
Table~\ref{tab:versions} gives the release, commit or source state that each part of this report describes.
Main is not a release, so a statement about main is not a statement about any release. No benchmark row (Section~\ref{sec:benchmarks}) and no run behind the measurement lessons (Section~\ref{sec:lessons}) whose build is recorded is on a v0.30.x release (Table~\ref{tab:lessons-runs} marks the builds that the records do not state); each is a record of the version it names.
The author maintains LCM-X and ran or caused every result here except AML's platform-run answering and scoring, which is the external check; the acceptance of the OmniMemEval rows on that benchmark's public results page records their provenance; no result was rerun independently (Section~\ref{sec:statements}).
Section~\ref{sec:limitations} lists what was measured for this report and what was not.

\begin{table}[!htbp]
\centering
\small
\caption{What each part of this report describes; v0.30.4 was the release GitHub marked Latest on 1 December 2026; later releases, up to v0.32.0 of 14 December 2026, are outside this report.}
\label{tab:versions}
\begin{tabular}{@{}P{2.9cm}P{10.9cm}@{}}
\toprule
Part & Release, commit or source state \\
\midrule
Sections~\ref{sec:intro}, \ref{sec:limitations}, \ref{sec:conclusion} & Releases up to v0.30.4; sources as of 1 December 2026, the storage audit of 4 December and follow-up checks of 5 December 2026. \\
Section~\ref{sec:background} & LCM paper, arXiv 2605.04050v1; lossless-claw up to v1.3.0; hermes-lcm main 707e4086; fork point 10cbb783. \\
Sections~\ref{sec:contract} and~\ref{sec:evidence-traces}, App.~\ref{app:traces} & Documents on main 8678f481; traces and gateway chats run on v0.30.4 (gateway on Hermes 0.21.5), 1 December 2026. \\
Section~\ref{sec:system}, App.~\ref{app:attribution} & Code on main 8678f481, configuration checked on v0.30.4; attribution on a full clone, 1 December 2026. \\
Section~\ref{sec:evidence}, Apps.~\ref{app:releases}, \ref{app:audit-rerun} & Seed receipts of 16 October 2026 (recorded at v0.27.0-rc8, commit 4e603ed6), rerun on v0.30.4 on 1 December; v0.30.0 audit on v0.30.0-rc6 and v0.30.4 soak on v0.30.4-rc1, each equal to its tag but for the release notes; notes and assets of v0.30.0--v0.30.4; storage audit of v0.30.4 and v0.30.3 inside Hermes 0.21.5, 3--4 December 2026, with checks of its records on 5 December, audit code at commit 319144b2. \\
Section~\ref{sec:benchmarks}, App.~\ref{app:benchmarks} & OmniMemEval: v0.28.0-rc1, 18 October 2026 (BEAM 10M on v0.28.0, 22 October); results page 8d1ff339. AML Cycle 2: v0.28.0 engine; Coding run 20--21 October 2026 (ancillary file anc/aml-coding-r3-manifest.md); board of 19 November. \\
Section~\ref{sec:lessons}; timing in Section~\ref{sec:limitations} & Delivery and timing runs of 19--20 November 2026 on v0.28.0 and main build ae042245; finding notes on main 8678f481, whose runs and builds are in Table~\ref{tab:lessons-runs}. \\
\bottomrule
\end{tabular}
\end{table}

%% file: sec2-background.tex
\section{Background and related work}
\label{sec:background}

\subsection{Lineage: LCM, lossless-claw, hermes-lcm and LCM-X}
\label{sec:lineage}

The LCM paper defines Lossless Context Management as a deterministic architecture for LLM memory and presents it as an extension of Recursive Language Models~\cite{zhang2025recursive}, with the engine rather than the model managing memory \cite[p.~1]{ehrlich2026lcm}.
It splits recursion into context compression and task partitioning. Compression uses a hierarchical summary DAG with lossless pointers to every original message; partitioning uses engine-run operators such as LLM-Map \cite[p.~1]{ehrlich2026lcm}.
An Immutable Store keeps every message verbatim, summaries are a derived cache over it, and ``lossless'' means stored and reachable, not that the agent will retrieve it \cite[p.~2]{ehrlich2026lcm}.
The paper obtained its OOLONG~\cite{bertsch2025oolong} results with its own agent, which also has operators that LCM-X lacks, so they do not carry over \cite[pp.~5--8]{ehrlich2026lcm}.

lossless-claw~\cite{martianengineering2026lossless} is an MIT-licensed TypeScript plugin for OpenClaw whose repository was created on 18 February 2026. It describes itself as based on the LCM paper and exposes the paper's three memory-access tool names.
hermes-lcm~\cite{schoettler2026hermes} brought LCM to Hermes Agent as an MIT-licensed Python plugin, starting on 6 April 2026, and credited lossless-claw as its inspiration the same day.
LCM-X continues the hermes-lcm repository, sharing its root commit and history up to the 6 August 2026 merge of v0.21.0-rc2.
Release v0.24.0 renamed the plugin and engine and kept the store, tool and configuration names.
The README credits the LCM paper as the basis and lossless-claw as inspiration.
Section~\ref{sec:statements} discloses the author's relation to lossless-claw.

\subsection{Agent memory systems}
\label{sec:related-memory}

MemGPT~\cite{packer2023memgpt} lets the model move data between in-context and external memory tiers, where LCM leaves that bookkeeping to the engine \cite[pp.~1--2]{ehrlich2026lcm}.
Mem0~\cite{chhikara2025mem0} extracts and consolidates salient facts, and A-MEM~\cite{xu2025amem} has the agent write linked notes that evolve. MemOS~\cite{li2025memos} unifies memory types in units that carry provenance metadata, and LightMem~\cite{fang2026lightmem} reports token and API-call counts beside accuracy.
Zep~\cite{rasmussen2025zep} keeps raw messages in an episode subgraph beside a temporal knowledge graph, and EverMemOS~\cite{hu2026evermemos} organises memory for long-horizon reasoning.
Four recent systems, closest to LCM-X, keep raw records beside a reduced view.

Folio~\cite{ruan2026folio} records history at three linked levels, down to raw source records. It folds older turns by programmatic view selection and keeps handles that its recovery tools use.
Its folds make no model call and take a median of 613\,ms, against 101\,s for model-written compaction in the same runtime.
LCM-X also returns handles, as \texttt{lcm\_expand} arguments on every recall hit. But its summaries call the host's auxiliary model, and its README states that every compaction runs on the turn thread.
The larger difference is ownership. Folio's runtime records its own history, while LCM-X receives the host's whole conversation each turn and must decide which rows are new (Section~\ref{sec:contract}).

CMV~\cite{santoni2026contextual} models a session as a version-controlled DAG of immutable snapshots. Its ``structurally lossless'' trimming keeps user and assistant messages verbatim and stubs large tool outputs.
Its losslessness is a property of one transform, evaluated as token savings for a single user~\cite{santoni2026contextual}.
LCM-X stores tool results as well and moves oversized payloads to files behind recoverable stubs. Its goal is to retain every captured record even when the host replays, merges or resumes its transcript, subject to the domain and exceptions of Section~\ref{sec:contract}, which include one executed loss.

Mnemon~\cite{wang2026mnemon} stores conversations as raw dated records, with no LLM on the write path. In the background, it builds topic timelines that point back to them.
It reports five of the six benchmark rows that OmniMemEval holds for LCM-X. It shares the answer model but not the grader, BEAM rubric or LoCoMo question subset, and its comparators omit LCM-X.

GrepMem~\cite{yang2026forget} keeps summarisation for the working context. It also appends every message, tool call, tool output and summary verbatim to a plain-text log, and gives the agent a regular-expression search tool once the first compaction has run.
It reports large gains on tasks that need exact details and little gain where summaries already keep what is needed~\cite{yang2026forget}. LCM-X pairs the same two parts in another form: an SQLite store, and full-text and vector recall tools.

\subsection{Benchmarks and leaderboards}
\label{sec:related-benchmarks}

LongMemEval~\cite{wu2024longmemeval} has 500 questions over five long-term memory abilities.
LoCoMo~\cite{maharana2024evaluating} has very long multi-session dialogues.
BEAM~\cite{tavakoli2026beyond} has 100 conversations of up to 10M tokens. HaluMem~\cite{chen2025halumem} tests extraction, updating and answering stage by stage, and PersonaMem-v2~\cite{jiang2025personamem} tests implicit preferences over 128k-token contexts.
OmniMemEval~\cite{memtensor2026omnimemeval} scores memory backends on all five through \texttt{add()} and \texttt{search()} only, each with its own setup~\cite{memtensor2026omnimemevalresults}.
The Agent Memory Leaderboard~\cite{agentmemoryleaderboardorganizers2026agent} runs Textual, Coding and Multimodal tracks, in which participants control only the Add and Search endpoints~\cite{aml2026docs}. It released its Cycle~2 results on 19 November 2026~\cite{aml2026cycle2results}.
On evaluation, Miller~\cite{miller2024adding} sets out standard errors for model evaluations, and Chanhnourack~\cite{chanhnourack2026auditing} reports that re-judging the same answers changed three labels.
On SWE-bench Verified, Liu et al.\ find that exact paired tests separate none of the adjacent pairs among the top thirty entries~\cite{liu2026converged}.

Two recent comparisons find plain retrieval over raw history a strong baseline. In one, it ranked first among the compared memory systems in six of seven benchmark and model settings~\cite{bao2026naive}; in the other, many dedicated memory systems scored below it~\cite{he2026memorytax}.
This bears on our own rows, which Section~\ref{sec:benchmarks} shows to be a retrieval treatment over raw messages and a short prefix of each session.

Several papers separate what a memory system delivers from what the reader does with it.
Roshchupkin and Khodorchenko track benchmark-labelled support turns through retrieval, reranking and the final answer context~\cite{roshchupkin2026evidence}. LongMemEval notes that its answer-location labels allow retrieval metrics when a system exposes its retrieval results~\cite{wu2024longmemeval}.
Our delivery metric (Section~\ref{sec:lessons-delivery}) measures the same kind of quantity, and we do not claim it as new.
UTILMEM and Xu et al.\ measure the next step, whether delivered evidence is used. In UTILMEM, a plain retrieval baseline's answers stayed well below an oracle-evidence reference even when most gold sessions were retrieved~\cite{qing2026utilmem}. For coding agents, most relevant memory entries that reached the model went unused~\cite{xu2026delivered}.
Shen restores gold evidence after eviction and re-answers, to tell destroyed evidence from retrieval misses~\cite{shen2026eviction}.
Jha and Cheema show that the judge alone moves a LoCoMo score by up to 7.2 points and the answer prompt alone by up to 9.3, with one answer pass per question~\cite{jha2026moves}. Our identical-code reruns (Section~\ref{sec:lessons-placebo}) add the repeat that such a design leaves out.

\subsection{Testing literature}
\label{sec:related-testing}

In property-based testing, a test states properties that should hold for a wide range of inputs, and the library generates cases that try to refute them~\cite{maciver2019hypothesis}.
Hypothesis's stateful testing tries to generate not just data but entire tests~\cite{hypothesis2026stateful}; LCM-X's occurrence checks are six such rule-based state machines.
Mutation testing measures a test set by its ability to detect faults deliberately seeded into the program as small syntactic changes~\cite{jia2011analysis}.
We read LCM-X's seed-regression rule as a narrow analogue, with reverted historical fixes in place of syntactic mutants.
Work on crash consistency shows that the correctness of application update protocols depends on file-system persistence properties that vary widely among Linux file systems~\cite{pillai2014all}, and bounded black-box crash testing has found crash-consistency bugs in mature Linux file systems by simulating power loss during a workload~\cite{mohan2018finding}.
LCM-X's restart machine models neither: it drops process state at durable boundaries (Section~\ref{sec:contract} and Appendix~\ref{app:releases}).
Apache Flink keeps application state consistent across failures through lightweight, consistent distributed snapshots~\cite{carbone2017state}.
The LCM paper uses ``exactly-once'' for operator items that workers claim by pessimistic locking \cite[p.~5]{ehrlich2026lcm}.
LCM-X applies the term to ingest from a host that may re-send its whole view without stable message identities. So deciding whether a row is new is a classification problem, not a checkpointing one (Section~\ref{sec:contract}).
For agents' tool writes, Li locates exactly-once in the tool contract. When a request may still be in flight, or may be delivered twice, no model or harness settles the outcome, and offering an idempotency key cut duplicate effects sharply~\cite{li2026exactlyonce}.
LCM-X meets the mirror case on the ingest side, where the host's rows may or may not carry a key.
Yadav shows a related ambiguity in temporal memory. A re-read of an old source and a genuine revert can give the same observed sequence of values while needing opposite answers, so no rule over that sequence alone is right in both~\cite{yadav2026oldfacts}.
The equal-text and unkeyed cases of Section~\ref{sec:contract} have that structure at the level of messages.
The two cases differ, though: an identical unkeyed resend cannot be told from a replay, while a reply that changes can be seen without a key and is still skipped by the positional rule (Section~\ref{sec:evidence-traces}).
 In our search, which was not systematic, we found no earlier statement of the problem for a memory plugin that receives a host's replayed transcript.

%% file: sec3-contract.tex
\section{The occurrence contract}
\label{sec:contract}

The LCM paper defines ``lossless'' as retention and reachability: every message produced in a session is kept verbatim in an immutable store and stays reachable through \texttt{lcm\_grep} or \texttt{lcm\_expand}~\cite[p.~2]{ehrlich2026lcm}.
In the paper's reference agent, LCM replaces the host's session management~\cite[p.~5]{ehrlich2026lcm}.
LCM-X instead plugs into the Hermes context-engine interface. After every turn, the post-LLM-call hook passes it the whole history, which we call a \emph{view}.
The host keeps its own transcript and can replay, merge, rotate, undo or resume it, so the hard question is whether a row is new at all. The project's identity ledger (\texttt{docs/identity-ledger.md}), read at \texttt{8678f481}, cites an inventory of 460 rules in nine systems that make this decision, taken at commit \texttt{9afb80d0}; we call them the content rules.

The contract is our reading of the exactly-once design document (\path{docs/exactly-once-ingest.md}), the property-check oracles (under \texttt{tests/invariants/}) and the storage audit tool, read on main at \texttt{8678f481}. The project does not publish it in one place.
The clauses of the design document quoted here are word for word the same at the v0.30.4 tag; the document differs from the tag in nine places (a locking fallback, the rollback paragraph and lists of tracked issues), and the rule catalogue (\texttt{docs/invariants.md}) in one row's list of issues. The oracles and the audit tool changed between the tag and this commit and were not compared clause by clause.
 The contract says what the store must hold. Reachability through \texttt{lcm\_grep} and \texttt{lcm\_expand} is outside it, and the v0.30.4 storage audit did not score its reconstruction metric (Section~\ref{sec:limitations}).
These sources and the reliability harness (\texttt{bench/instruments/reliability}) count occurrences differently, so we keep them apart. Where none defines a point, we mark an open definition.

\paragraph{The contract in brief.}
The contract has five clauses. The paragraphs that follow give the sources of each and the cases they leave open.
(i) Every occurrence of a message in the audit's domain, the host transcript, is expected in the store, and it is lost when no stored row of its lineage carries it.
(ii) A replay, a later observation of a stored occurrence, must not create an occurrence.
(iii) Equal text sent again is a new occurrence.
(iv) An extra copy is visible when a relation links it to an earlier row and silent otherwise.
(v) With no proof that a row is a replay, the design's target rule is to store it, preferring a possible second copy to a possible loss. One stated convention narrows this: an unkeyed row replaced in place by identical text is taken as a replay and adds no row. The traces of Section~\ref{sec:evidence-traces} show a further case, a changed reply, where the shipped rules do not follow the target.
So an identifiable replay adds no row, and a doubtful one may add a linked row. Apart from the five clauses, the design sets an operational budget for such rows: visible-doubt rows are at most 1\% of stored rows.
Clauses (i) and (iii) ask for preservation: every expected occurrence has a stored row. Clauses (ii), (iv) and (v) govern replay handling: when an extra stored row is allowed and how it is marked. A store can meet the first group and still accumulate linked copies.

\paragraph{Observation and occurrence.}
A view re-presents every earlier message the host still shows, so one occurrence is observed many times. An observation is not an occurrence.
For the audit, expected occurrences are rows of the host's transcript database, counted per lineage (a session and its rotation children) by role, edge-stripped content, timestamp and tool fields.
A host row that holds a sent message plus text the host appended later, such as its to-do snapshot, is an open definition in these sources: the audit counts it as missing, and Section~\ref{sec:evidence-audit} reads five such rows by the message that was sent.
For the property checks, an occurrence is a row a generated turn appends, each with a distinct timestamp and host uid.
In the design, each occurrence has an immutable id and an ordinal, unique per lineage.

\paragraph{Replay and repetition.}
A replay is a later observation of a stored occurrence. It is a re-presented row, a view resent after a restart or retry, or a row carried into a rotation child.
It must not create an occurrence. In the audit, a carried copy keeps its original's timestamp and collapses with it.
Equal text sent again is a new occurrence in all three sources. The property oracle ``records deliveries, not distinct text'', and the audit counts a repeat by its own timestamp.
The historical \#633 defect broke this: a repeated \texttt{/steer} message was stored once (Appendix~\ref{app:releases} reports its seed on v0.30.4).
The design names one undecidable case. With neither uids nor timestamps, a row re-sent identically in place, view length unchanged, is taken as a replay, a disclosed limit.

\paragraph{Revisions and composites.}
After a host undo, the undone rows are not expected and the resend is new. LCM-X keeps its copies of the undone rows; the audit excuses them when their timestamps equal the host's.
One stored row can carry two expected occurrences, as when the host merges two user messages. A composite witness links it to its parts.

\paragraph{What decides in a release.}
The design's ranked classifier, deciding by uid, timestamp, tool-call id and position, is a later phase.
From v0.30.0 to v0.30.4 the ingest ledger accepts only \texttt{off} and \texttt{shadow}, and defaults to \texttt{shadow}. So the content rules decide and the ledger records occurrences beside them.
The design's target rule is ``with no proof, store'': it prefers a possible second copy to a possible loss. The traces below show one case where the shipped rules do not follow it.

\paragraph{Domain, acknowledgement and durability.}
The audit's domain is the host transcript, so a row the host persisted but never handed to the hook is still expected. Examples include rows a kill leaves in an abandoned compaction child (\#2624) and a failed turn's user row (\#2042); storing either is opt-in from v0.30.1.
Auxiliary, bypassed and ignored sessions, redacted content and operator deletions are outside it.
LCM-X sends the host no acknowledgement and records ingest failures instead of raising them. Inside the engine, the boundary is one \texttt{BEGIN IMMEDIATE} transaction for rows, bindings and relations.
The audit reads only the final databases, so a row stored late counts as stored.
The restart checks model lost process state after committed transactions, not power loss (Section~\ref{sec:related-testing} and Appendix~\ref{app:releases}).
The message table has no identity key, so identity is inferred from content, and from stamps and uids where the host sends them.

\paragraph{Lost, duplicated, visible and silent.}
In the audit, an occurrence is lost when no stored row of its lineage carries it. A row is an extra copy when its key is stored more often than it is expected.
An extra copy is visible when a relation such as \texttt{possible\_replay\_of} or a composite witness links it to an earlier row, and silent otherwise.
A row stored but missing from what the model sees is not lost under this contract.
Identity is computed on content as stored (since v0.30.1 a lone UTF-16 surrogate becomes U+FFFD). Whether ``verbatim'' means byte equality, and whether the host keeps a partially streamed reply, stay open.

\paragraph{Where the contract is exercised.}
Section~\ref{sec:evidence-traces} runs the cases of Table~\ref{tab:occurrence-traces} against a stub host, and twelve short chats on a real gateway.

Under this contract, LCM-X's exactly-once work is an occurrence-preservation design with an exactly-once goal on a stated domain. Its disclosed exceptions include one executed loss shape: a reply that changes and arrives with neither a uid nor a timestamp (\#7, executed on a stub host only). On a real gateway, the paths we drove did not reach that loss.

%% file: sec4-system.tex
\section{System and post-fork additions}
\label{sec:system}

This section describes the code on the LCM-X main branch~\cite{lcmx2026repo} at commit 8678f481 (29 November 2026), a source-inspection snapshot. LCM-X was forked from hermes-lcm at commit 10cbb783 (6 August 2026), whose plugin manifest gives version 0.21.0-rc2 (Section~\ref{sec:lineage}). Table~\ref{tab:versions} gives the version that each part of the report describes.
Release v0.30.4 (tag commit 0ab11607, 26 November 2026) was cut on a release branch and is not an ancestor of 8678f481. Between the two, 90 files differ outside the test, benchmark, documentation and release-note directories.
We therefore claim no code equivalence. Still, every numeric default, tool count, host requirement and schema version quoted below is the same in the v0.30.4 tree.
Table~\ref{tab:lcm-map} maps each component of LCM~\cite{ehrlich2026lcm} onto its LCM-X counterpart.

\subsection{Mechanisms}
\label{sec:system-mechanisms}

\paragraph{Store and summaries.}
Like LCM~\cite[p.~2]{ehrlich2026lcm}, LCM-X is designed to keep every captured message verbatim in an immutable store. It builds the active context from summaries and a protected fresh tail of recent messages.
That is a design aim, not an achieved guarantee. Section~\ref{sec:contract} states the domain and exceptions under which ingest is meant to retain a message, and reports one shipped shape in which it does not.
The store is a plugin-local SQLite database with FTS5 full-text indexes (core schema version 5), not the embedded PostgreSQL of LCM's reference implementation.
A summary node lists its typed source ids: raw messages for a leaf node, child summaries for a condensed node. Lineage queries can therefore walk from any node with intact source ids down to raw rows; this report does not measure that reachability.

\paragraph{Compaction.}
LCM-X implements LCM's three-level escalation (a detailed summary, a bullet summary at half the budget, then deterministic truncation) with the same smaller-than-source check~\cite[p.~4]{ehrlich2026lcm}.
Compaction starts at 0.75 of the context window, the fresh tail keeps the newest 24 messages up to 24{,}000 tokens, and four same-depth summaries trigger condensation.
Scheduling is the main divergence. LCM compacts asynchronously between a soft and a hard threshold~\cite[pp.~3--4]{ehrlich2026lcm}. LCM-X compacts at one threshold on the turn thread, so the user waits for it.
Background leaf preparation has shipped off by default since v0.28.0-rc1 and is still off in v0.30.4.

\paragraph{Host integration.}
LCM-X is a Hermes Agent context engine: it subclasses the host's \texttt{ContextEngine}, overrides its compaction methods, and requires Hermes 0.21.3 or later.
After every completed turn, the \texttt{post\_llm\_call} hook hands ingest the whole conversation history, a view in the terms of Section~\ref{sec:contract}. Ingest records failures instead of raising them to the host.

\paragraph{Recall.}
The manifest declares 16 tools, 13 advertised by default, including LCM's \texttt{lcm\_grep}, \texttt{lcm\_describe} and \texttt{lcm\_expand}~\cite[p.~10]{ehrlich2026lcm}.
\texttt{lcm\_recall} searches all conversations with three arms: full text over raw messages, and nearest-neighbour search over summary vectors and over verbatim chunks of about 600 tokens. Weighted reciprocal rank fusion, $\sum_a w_a/(60+r_a)$, fuses the arms with weights 0.5 (full text), 1.0 (summary vectors) and 1.0 (chunks). Before delivery, \texttt{lcm\_recall} and \texttt{lcm\_grep} merge exact copies of a message, rows that share session, conversation, source, role, tool fields, content and host timestamp, into one hit that lists the other copies (\#1681). Copies stay separate hits when their timestamps differ or either has none, since content alone cannot tell a replay from a real repetition. So a marked copy, which the contract prefers to a loss, can take a second place in a result; we did not measure how often.
Local bge-small-en-v1.5 embeddings have been the code default since v0.29.0.
LCM's second mechanism, recursive task partitioning through \texttt{llm\_map} and \texttt{agentic\_map}~\cite[pp.~5, 10--11]{ehrlich2026lcm}, has no LCM-X counterpart.

\subsection{Message identity}
\label{sec:system-identity}

The identity layer was added after the fork. From v0.26.0 the engine records the host's message uids in a droppable side table. In the default shadow mode they count agreement with the content rules and decide nothing.
On the host side, Hermes Agent (repository \texttt{NousResearch/hermes-agent}) gives newly persisted messages a durable uid from release 0.21.6 (2026-10-08). The uid reaches context engines, and the gateway replay keeps it on every role. Older rows get one only as a later backfill reaches them, and a row not yet written to the database has none. Release 0.21.6 is the first stable release containing Hermes Agent PR~\#126687 (merged 2026-09-28), which was salvaged from our PR~\#126307 in that repository.
Per-message timestamps on live messages came earlier, from Hermes contributors, in Hermes Agent PR~\#86783 (merged 2026-08-15; first stable release Hermes 0.20.2).
These host facts were read from the Hermes code and history (pointers in the ancillary file anc/hermes-host-facts.md), not measured; Section~\ref{sec:evidence-traces} gives what arrives at the continuous-integration (CI) pin, Hermes 0.21.5.
The v0.30.0 notes name storing each message once across retries, replays and restarts as the release goal. The v0.30.2 notes restate a policy that bounds this goal: where the engine cannot tell whether a row is stored, it stores a possible second copy rather than risk a loss.

\subsection{Attribution}
\label{sec:system-lineage}

Beyond the lineage of Section~\ref{sec:lineage}, we traced 33 features through the public history (method and limits in Appendix~\ref{app:attribution}).
For 19 of the 33 features the selected code marker predates the fork, and for 14 it does not.
The message store, the summary DAG, three-level escalation and the three LCM tools are in the hermes-lcm initial commit.
What LCM-X added falls into four groups: compaction control (an absolute threshold, fresh-tail yield, the exit fit, background leaf preparation); recall changes (a full-text anchor, a stemmed index, a local-embedding companion); the identity and loss-rule layer (host uids, the rule catalogue, the ingest ledger); and other harnesses (an MCP reader, Claude Code capture, Codex recall, a store contract).
The fork column records where code landed, not who wrote it.

%% file: sec5-evidence.tex
\section{Evidence for losslessness}
\label{sec:evidence}

The contract of Section~\ref{sec:contract} says what counts as stored, lost or duplicated.
This section sorts the evidence that LCM-X meets it into four classes and names each by what it shows.
A seed-regression test fails when the fix for one named past defect is reverted and passes when the fix is restored.
A property-based check runs generated sequences over a small stated domain against an oracle.
A storage audit compares the final store of a driven run with the host's own transcript and publishes counts.
A release procedure records what a release decided, including which specified rows were not run.
The executed traces of Table~\ref{tab:occurrence-traces} (Appendix~\ref{app:traces}) are single illustrative behaviours, not a fifth class of coverage.
None of these shows that LCM-X never loses or duplicates a message, and we make no such claim.
For this report we reran the first two classes on the v0.30.4 tag. They need no network and no model calls (Table~\ref{tab:reruns}).
We also ran one storage audit, of v0.30.4 and v0.30.3, which used a live model (Section~\ref{sec:evidence-audit}).

Figure~\ref{fig:comparisons} sets the four comparisons of this section side by side.

\begin{figure}[tbp]
\centering
\footnotesize
\begin{tabular}{@{}P{0.15\linewidth}P{0.18\linewidth}P{0.19\linewidth}P{0.16\linewidth}P{0.20\linewidth}@{}}
\toprule
Comparison & Reference record & Matched on & Undo and host edits & What it supports \\
\midrule
Gateway check (Section~\ref{sec:evidence-traces}) & the host's final transcript of each chat & role, text and timestamp; an outside delivery by the row that joins it to the reply before it & rows the host no longer shows are not compared & every final host row had a stored match: 124 of 128 directly, 4 in joined rows \\
Pinned storage audit (Section~\ref{sec:evidence-audit}) & the host's transcript database, per lineage (a session and its rotation children) & role, content, timestamp and tool fields (exceptions in Section~\ref{sec:contract}) & rows of undone turns are set aside; text that the host appends counts as part of the row & FAIL on both versions: 3 and 2 host rows missing, each with a stored row counted as a silent extra copy \\
Send-by-send check (Section~\ref{sec:evidence-audit}) & the driver's log of prompt calls & conversation, text and call window & a cancelled call counts with its resend; undone prompts are included & a distinct stored match for each of 932 prompts; for 447 a substituted copy cannot be excluded \\
Source-link check (Section~\ref{sec:evidence-audit}) & the store's own summary nodes & source ids and the span they cover & not applicable & all recorded links resolve; the leaves list every row of the summarised spans \\
\bottomrule
\end{tabular}
\caption{What each comparison of this section matches and what it supports. The first three compare the store with a record made outside it; the fourth reads the store alone.}
\label{fig:comparisons}
\end{figure}

\subsection{Traces on a stub host and chats on a real gateway}
\label{sec:evidence-traces}

\paragraph{Executed traces.}
We drove the cases of Table~\ref{tab:occurrence-traces}, in 29 variants, through the plugin's registration and post-LLM-call hook on the v0.30.4 tag. We ran them against the project's continuous-integration host stub, with a fresh store per variant and no model calls (Appendix~\ref{app:traces}; ancillary files anc/traces/).
Of the 29 variants, 22 stored the roles and texts, in order, that the clause specifies, 2 (restamped copies) have none to compare, and 5 differ from the design target. The verdict compares only stored roles and texts; it does not check relations or bindings. One of the 22 agrees with a clause that is itself a disclosed limit: an unkeyed retry that yields identical text is taken as a replay, so the store does not record it as a second occurrence.
One of the two restamped variants stored a second copy of a user row with no relation to the first. If the host's transcript holds one row there, that copy is a silent extra copy under this contract. We did not check whether a host restamps a row in place.
In two of the five that differ, the stub host sends no timestamps or uids. It replaces its last exchange in place with the same user text and a new reply.
v0.30.4 did not store the new reply then, after a later turn grew the view, or at session end: it is lost, not late.
The same replace with timestamps stored both rows, and an unkeyed growing view stored every row.
The other three have stamped user rows and unstamped replies. Our reading of the Hermes code gives that pattern for its messaging gateway (below): user rows keep their timestamps, replies replayed from the stored transcript carry none, and the live reply of the current turn is stamped. With those keys, a replay of text rows adds no row, also after a restart, and a reply replaced during a live turn is stored, because the live reply is stamped. The restart variant stored nothing twice; the real-gateway run below shows when second copies do appear. But a reply that has changed and arrives without a timestamp before the ingest cursor is not stored. That holds in two gateway-shaped variants, and in a third that copies a view from the issue itself, in which no reply is stamped. A control that differs from the first only by a timestamp on that reply stores it.
The design document at the tag gives the rule behind all five: unkeyed rows are decided by position, so a replace or a merge counts as not-new (\#7, open on 2026-12-01). So here the shipped rule departs from ``with no proof, store''.
How the audit counts an in-place edit, and what happens to edits keyed by uid, stay unstated.
The traces illustrate; they are not a sample and give no rate. Appendix~\ref{app:traces} lists what they do not show.
The three uid variants wrote no uid bindings (Appendix~\ref{app:traces}), so they say nothing about uid-keyed decisions. The agreement rate between host uids and content rules still needs host data (Section~\ref{sec:limitations}).

\begin{table}[tbp]
\centering
\footnotesize
\caption{What the ingest hook could tell from the view it was handed, in the stub traces on v0.30.4 (variant names as in anc/traces/VARIANTS.md, described in Appendix~\ref{app:traces}). ``Decidable'' means that the two histories give the hook different input; it says nothing about how often a host produces the case.}
\label{tab:trace-classes}
\begin{tabular}{@{}P{0.27\linewidth}P{0.24\linewidth}P{0.20\linewidth}P{0.21\linewidth}@{}}
\toprule
Case & Is it decidable from the input? & Shipped decision & Outcome \\
\midrule
A replay whose rows keep their timestamps & yes, by the timestamp & replay, no row & agrees with the contract \\
Rows that also carry a uid field (three variants: a replay, an equal-text resend, an undo and resend) & in principle, by the uid & the same stored rows as without it; no uid binding was written & uid-keyed decisions were not exercised \\
An unkeyed view handed again unchanged (R6b), against an unkeyed retry that yields identical text (R6c) & no: the two histories give the same input & replay, no row & right for the replay; a real identical retry is not recorded (a disclosed limit) \\
A reply that changed, with a timestamp (R4, R7c2) & yes, by the timestamp & new, stored & agrees with the contract \\
A reply that changed, with neither timestamp nor uid, at an unchanged position (R6, R6d, R7c, R7d, R7e) & yes: the text differs & decided by position: not new & the new reply is not stored (\#7) \\
A user row carried again under a new timestamp (the two restamped variants) & no: a carried row and a real resend can show the same text, position and fresh timestamp & stored again in one variant, with no relation to the first row & left open by the contract's sources \\
\bottomrule
\end{tabular}
\end{table}

\paragraph{A run on a real gateway.}
The traces above use a stub. We therefore also ran LCM-X v0.30.4 inside a real Hermes messaging gateway at the continuous-integration pin, Hermes 0.21.5 (\texttt{f97608f1}), where no \texttt{message\_uid} exists. Hermes's own end-to-end harness started the gateway. Only the chat platform's wire and the model were replaced, the model by Hermes's scripted local server (Appendix~\ref{app:traces}; ancillary folder anc/realhost/).
We drove twelve short text chats through ordinary turns, \texttt{/retry}, \texttt{/undo}, a message delivered into the chat from outside a turn, and gateway restarts. There were three runs, of 22, 27 and 20 turns. The first two share six chats and gave the same counts for them; the third added five chats.

Across the 69 calls in which the plugin writes its store, the lists handed to it held 152 user rows, 69 live replies and 83 replayed replies. Every user row and every live reply carried a timestamp, and no replayed reply did. So the key pattern of the mixed-key traces is what this gateway sends. This is measured for text turns on one host build; the code paths and their exceptions are in Appendix~\ref{app:traces}.
The project's issue \#1674 states the same pattern from its own reading of the Hermes code.

No row of the final host transcripts was missing from the store. Of their 128 rows across the three runs, 124 had their own stored row with the same role, text and timestamp. The exceptions are the rows delivered from outside a turn, in two chats of each of the first two runs: each was stored inside a row that joins it to the reply before it. Appendix~\ref{app:traces} gives the check and its two deletion controls.
But the plugin stored second copies. After \texttt{/retry}, after \texttt{/undo} and after the outside delivery, the gateway built a fresh agent. On that agent's first turn the plugin stored every replayed reply again: one, two or three copies for one, two or three earlier replies. Each copy is linked to its original by a relation, so these are visible copies under the contract. The copies came again. A second \texttt{/retry} stored the same reply a third time. In a chat with one \texttt{/retry}, each of two later restarts stored every replayed reply again, three and then four, so that the store ended with 20 rows for a transcript of 10. A chat with no such step stored no copy at the same two restarts, as in the first two runs.
The outside delivery reached the plugin merged into the reply before it, because Hermes joins consecutive assistant rows when it loads a transcript. That is a changed reply with no timestamp, the case the stub loses. Here the plugin stored it, as a new row holding both texts.
So none of the paths we drove reached the loss of \#7 on this gateway. Where earlier replies were replayed to a fresh agent after such a step, they were stored again as copies. We did not exercise tool rows, compaction, long sessions or hosts with message uids. Nor did we drive a path on which the gateway keeps its agent while the transcript changes behind it, which is what the stub's losing variants assume.

Appendix~\ref{app:traces} gives the seven cases with their specified and observed outcomes (Table~\ref{tab:occurrence-traces}), the public record of the two defect classes and the details of the stub traces and the gateway runs.

\subsection{Storage audits}
\label{sec:evidence-audit}

The only storage audit whose counts are attached to a release is one driven run on one host build for v0.30.0: 1{,}166 rows expected and 1{,}174 stored (three stored rows each hold two expected rows, so $1{,}166 - 3 + 11 = 1{,}174$), 0 missing, 11 visible extra copies (7 composite, 4 replay) and 0 silent ones, over 454 turns, 31 compactions, 12 restarts and 127 tool calls (Appendix~\ref{app:releases}; Table R3 of the ancillary file anc/appendix-release-record.md).
Every published count agrees with the audit's machine-readable output attached to the release.
The run used the final candidate rc6, whose tree differs from the tag only by the release-notes file. So does the tree of v0.30.4-rc1, on which the v0.30.4 soak ran (Appendix~\ref{app:releases}).
The v0.30.0 audit's two hand-check questions were added after the run, and parts of the adjudication packet after the audit summary had been read. So the receipt calls the check an independent reading of the evidence, not a test fixed in advance.
No public record shows that the audit ran positive controls such as deleted rows or inserted silent copies.
The receipts attached to v0.30.1 and v0.30.4 hold no storage-audit counts. v0.30.1's list of rows not run includes the certifying driven run, and v0.30.2 and v0.30.3 attach only an install manifest.

For this report we ran a second audit, outside the release receipts, with its settings and audit version fixed before the counted run: v0.30.4 and its predecessor v0.30.3 on one host build (Hermes 0.21.5), one counted run each, with a live model (gpt-6-luna at medium effort), so the runs are not deterministic.
A scripted driver sent a seeded plan through two entry points of the host, the Agent Client Protocol (ACP) server and the terminal gateway, and the audit compared, row by row, what the host's database displays with what the store holds. The driver and the audit tool are the project's gate kit (the audit kit of this report), \texttt{bench/instruments/gate\_kit} in the LCM-X repository~\cite{lcmx2026repo}, run at commit 319144b2, which reached main on 4 December 2026, after the snapshot 8678f481 cited elsewhere. The ancillary file anc/audit-v0.30.4/RESULTS.md gives the host build, the two tags, the driver's seed and flags and the model, which a rerun needs; because a live model answered the turns, a rerun will not reproduce the counts exactly.

A first run, begun on 3 December 2026, is not counted: it reached 11 compactions per arm against the audit's floor of 20.
Its audit version also printed FAIL, on two shapes of the host's own bookkeeping rows that it did not recognise: a placeholder reply and a recovery prompt that the host adds after an empty reply and does not save, and a carried copy of a user row with the host's to-do snapshot appended.
After we had read that output, the audit was corrected for these and for a third shape, user rows into which the host had merged LCM-X's summary carrier, and the driver was changed to send five pasted prompts of up to 28,000 characters before each compaction request (pull request \#3252), all before the rerun.
The counted rerun of 4 December made 938 prompt calls per arm, none of which raised a driver error, and met every coverage floor (Table~\ref{tab:audit-rerun}).
The 70 and 68 compactions that the audit counted are ones that completed; a further 18 passes on v0.30.4 and 7 on v0.30.3 ended without publishing a summary (Section~\ref{sec:limitations}).

As run, the pinned audit (the version fixed before the counted run) printed FAIL on both arms: 3 rows missing and 3 silent extra copies on v0.30.4, 2 and 2 on v0.30.3, beside 4 and 3 visible extra copies that LCM-X itself had labelled.
Its positive controls, five deleted rows and five inserted silent copies in copies of the store, were found on both arms; a further control, for externalized payload files, did not run because the run left none (Section~\ref{sec:limitations}).
A hand check made after the verdict found all five failing pairs to be one shape: the host's only row of a pasted prompt is the paste followed by the host's own to-do snapshot, a list it appends after a compaction, while the store holds the paste alone, once, at the same timestamp, and the driver sent it once.
The corrected audit recognises that snapshot on a carried copy of a row, not on the host's only row of it.
The audit compares texts literally, so it counts each host row as missing and its stored paste as a silent copy; on the hand check, not the printed verdict, each of the five pasted prompts is stored exactly once (Figure~\ref{fig:audit-pair}). The text that the host appended to its own row is not part of the stored row and accounts for the literal mismatch.
A second hand check, required before the run, covered the 12 and 11 rows in which the host merged LCM-X's summary carrier (the message carrying its summaries) into a user row: within each row's conversation, the store holds as many plain rows of its text as the driver sent. This is a count check: it would not see a lost send offset by a second copy of the same text.
A send-by-send check, made after the verdict, narrows that gap for the prompts the driver sent, against the driver's own log.
The driver made 938 prompt calls on each arm; six were cancelled and sent again with the same text, and the host records each such pair as one row, so they count as 932 prompts.
Each of the 932 had a distinct stored match by conversation, text and call window: exactly one stored row of its text, in the same conversation, with a timestamp after the previous prompt's call in that conversation returned and not after its own return (for a cancelled call and its resend, the resend's return). For a cancelled call and its resend, which count as one prompt, the host's transcript holds the text at one timestamp, that of the cancelled call, and the store holds it once (anc/audit-v0.30.4/RESULTS.md, section 7b).
The windows of different prompts in one conversation do not overlap, because the driver's calls there are sequential.
The check cannot tell a row written by a send from a copy of an identical earlier text that carried a timestamp inside that send's call window.
That limit applies to 447 of the 932 prompts on each arm, whose text had been sent before in the same conversation (58 distinct texts); for the other 485, no earlier send in the conversation had the same text.
A text-free extract of this join, one line per prompt with its conversation, text group, call window and matched row, is in the ancillary files (anc/audit-v0.30.4/sends-v0.30.4.csv and sends-v0.30.3.csv), so the 932 distinct matches and the repeated-text group can be checked.

The only other stored row of a sent text, on each arm, is the copy of one pasted prompt that LCM-X had labelled as a possible replay; with one stored row deleted or copied, the check reported it on each arm.
The audit sets aside 78 and 104 rows of undone turns; the user prompts among them are among the matches.
So the two comparisons give two findings. The literal comparison with the host's rows fails on the five pairs (Table~\ref{tab:audit-pairs}). The comparison with what the driver sent finds, in these runs, a distinct stored match for each of the 932 prompts per version and no unlabelled second row of a sent text; for 447 of them the match could have come from an earlier identical text. For the model's replies and the tool rows, the evidence is the audit's comparison with the host's transcript, that is, with the host's own database. That comparison leaves out three empty assistant replies per arm, which have nothing to score, and on v0.30.4 the two rows that the host added and did not save (see ``Reading the counts'' below).
Also after the verdict, as a sensitivity calculation under a matching rule that depends on the store, not a second verdict, the same audit, reading such a host row without its snapshot only where the store holds the text at the row's timestamp, reports 0 missing rows and 0 silent copies on both arms, and still reports a planted deletion and a planted copy. The evidence that explains the five pairs is the host-first enumeration of Table~\ref{tab:audit-pairs}.
The audit did not run its reconstruction metric, and it covers one host build, one model and one counted run per arm (Section~\ref{sec:limitations}).

\begin{figure}[tbp]
\centering
\footnotesize
\begin{tabular}{@{}P{0.26\linewidth}P{0.36\linewidth}P{0.30\linewidth}@{}}
\toprule
Driver's log & Host's transcript & LCM-X store \\
\midrule
One call sends the paste $p$. & One row holds $p$, a blank line and the host's to-do snapshot, with timestamp $t$. & One row holds $p$, with timestamp $t$. \\
\midrule
\multicolumn{3}{@{}P{0.96\linewidth}@{}}{\textbf{Literal comparison (the pinned audit).} No stored row has the text of the host's row: one missing row. No host row has the text of the stored row: one silent extra copy. Verdict: FAIL.} \\
\multicolumn{3}{@{}P{0.96\linewidth}@{}}{\textbf{Comparison with what was sent (made after the verdict).} The driver sent $p$ once and the store holds $p$ once, at the timestamp of the host's row: one prompt, one distinct stored match.} \\
\bottomrule
\end{tabular}
\caption{One failing pair of the storage audit and its two readings. All five failing pairs have this shape (Table~\ref{tab:audit-pairs}).}
\label{fig:audit-pair}
\end{figure}

\begin{table}[tbp]
\centering
\footnotesize
\caption{Results of the v0.30.4 storage audit, counted rerun of 4 December 2026: one run each of v0.30.4 and its predecessor v0.30.3 on one host build (Hermes 0.21.5) with a live model, audited at the version fixed before the rerun. The verdict is the audit's own, as run. The two hand-check rows are separate readings that do not change it, the row of driver messages is the send-by-send check against the driver's own log, made after the verdict (six cancelled calls are counted with their resends), and the last two rows are the source-link check of the summaries, also made after the verdict. Coverage against the audit's floors is in Table~\ref{tab:audit-rerun}.}
\label{tab:audit-result}
\begin{tabular}{@{}lrr@{}}
\toprule
 & v0.30.4 & v0.30.3 \\
\midrule
Prompt calls sent by the driver & 938 & 938 \\
Rows expected & 2,334 & 2,405 \\
Rows stored & 2,341 & 2,411 \\
Missing & 3 & 2 \\
Silent extra copies & 3 & 2 \\
Visible extra copies & 4 & 3 \\
Rows in doubt & 4 of 2,421 (0.17\%) & 3 of 2,515 (0.12\%) \\
\midrule
Verdict of the pinned audit, as run & FAIL & FAIL \\
Failing pairs explained by the hand check & 3 of 3 & 2 of 2 \\
Merged summary rows with matching counts in the hand check & 12 of 12 & 11 of 11 \\
Driver messages matched to a distinct stored row & 932 of 932 & 932 of 932 \\
Summary source links that resolve & 1,842 of 1,842 & 1,956 of 1,956 \\
Rows in summarised spans that a summary lists & 1,842 of 1,842 & 1,952 of 1,952 \\
\bottomrule
\end{tabular}
\end{table}

\paragraph{Reading the counts.}
In Table~\ref{tab:audit-result}, the two hand-check rows are separate readings that do not change the verdict: a failing pair counts as explained when the host row is a pasted prompt followed by the host's to-do snapshot and the store holds the paste once at the same timestamp, and a merged summary row, a user row into which the host merged LCM-X's summary carrier, when, within its conversation, the store holds as many plain rows of its text as the driver sent.
``Rows stored'' counts the rows the audit scores by lineage, while the share of rows in doubt is taken over every row in the store. On each arm three of the stored rows are empty assistant replies, which hold no text and no tool call for the audit to score, so the rows stored exceed the rows expected, less the missing and plus the extra copies, by three. The store holds 2,421 and 2,515 rows in all: beyond the rows stored, 78 and 104 are rows of undone turns, which LCM-X keeps and the audit sets aside (Section~\ref{sec:contract}), and 2 on v0.30.4 are a placeholder reply and a recovery prompt that the host added after an empty reply and did not save.
``Compactions followed by a restart'' counts compactions with a later restart in the same conversation, so it can exceed the number of restarts.
Rows in doubt are the stored rows that LCM-X itself labels as generated or as a possible replay, as a share of every row in the store, which the design budgets at 1\% (Section~\ref{sec:contract}); in the short gateway chats of Table~\ref{tab:native} linked copies are 5 of 51, 8 of 64 and 10 of 50 stored rows in the three runs (8 of 20 in one chat). Neither set is a rate for users' stores; together they show how much the workload and the host's entry point matter. Both audit stores are below the design's 1\% target; linked copies alone exceed it in each of the short gateway runs.

\paragraph{Source links of the summaries.}
The contract covers retention, and the audit kit has no instrument for reachability.
As a first step at the storage level, we read the summary nodes of both stores after the run, read-only, on 5 December 2026 (anc/audit-v0.30.4/RESULTS.md, section 7e).
On v0.30.4 the store holds 91 summary nodes in 9 sessions, all built directly on messages.
Their 1,842 source links all resolve to stored rows of the node's own session, no row is the source of two nodes, and in each session every stored row from the first to the last summarised row is the source of a node.
The other 579 rows are 501 that follow the last summarised row of their session and 78 in sessions without a summary.
On v0.30.3, 90 nodes built on messages hold 1,952 links with the same result, and one node built on four of them reaches 103 rows; the other 563 rows are 481 after the last summarised row and 82 in sessions without a summary.
With one link broken or one source dropped in the reading, the check reported it on each arm.
So all recorded source links resolve, and the leaf summaries together list every stored row in the summarised spans.
The check does not exercise the retrieval tools, and it does not show which summaries the model saw.

\subsection{Regression tests, property checks and the release record}
\label{sec:evidence-tests}
Three further kinds of evidence are narrower, and Appendix~\ref{app:releases} gives each in full (Table~\ref{tab:reruns}).
Seed-regression tests re-seed a named past fault. Rerun on v0.30.4 with inverse patches ported for this report, 12 of 13 detect their defect; the thirteenth no longer binds, because a later fix also blocks its defect.
Six property-based state machines pass 500 examples each on v0.30.4. They key every row, so they cannot reach the loss that the traces of Section~\ref{sec:evidence-traces} show.
The release record is a record of relative gates: a candidate may ship a loss or duplicate shape that the previous release also shows, as a known issue. Every release from v0.30.0 to v0.30.4 shipped with at least one specified row not run or not green, each disclosed in its notes, and the gate missed one loss in v0.30.0 and v0.30.1. So a release bar met in this way is a release decision, not a storage audit.

%% file: sec6-benchmarks.tex
\section{Benchmark results and what they test}
\label{sec:benchmarks}

LCM-X has two public leaderboard placements, both of v0.28.0-era code.
The first is a set of contributor-run rows on the OmniMemEval user-memory track~\cite{memtensor2026omnimemeval}, over LoCoMo~\cite{maharana2024evaluating}, LongMemEval~\cite{wu2024longmemeval}, BEAM~\cite{tavakoli2026beyond}, PersonaMem-v2~\cite{jiang2025personamem} and HaluMem~\cite{chen2025halumem}.
The second is two entries in the Agent Memory Leaderboard (AML) Cycle 2~\cite{agentmemoryleaderboardorganizers2026agent,aml2026cycle2results}.
We ran every OmniMemEval row.
For its entries, AML ran the agent, answerer and scoring, and we supplied only memory.
None of them measures the losslessness work of Section~\ref{sec:evidence} (versions: Table~\ref{tab:versions}).
The adapter that produced them~\cite{lcmx2026omnimemevaladapter} also decides what was evaluated, so we state that first.

\begin{table}[tbp]
\centering
\small
\caption{Engine paths exercised by the OmniMemEval adapter at harness commit 16264031, which produced every OmniMemEval row except BEAM 10M (on LCM-X v0.28.0-rc1, whose executable code the project reports as identical to v0.28.0) and, behind the project's gateway, both AML entries (on v0.28.0). At the BEAM 10M harness commits (cd955c46, 282be0b8) the adapter file is one and the same, and every row of this table reads the same there; against 16264031 it differs in the handling of user ids, in batched embedding calls and in a retry path that reuses the rows already stored for a repeated session. ``Exercised'' means that the code path runs, not that it returned hits. Code pointers: ancillary file anc/aml-adapter-defects.md.}
\label{tab:adapter-paths}
\begin{tabular}{@{}P{5.0cm}P{1.6cm}P{6.6cm}@{}}
\toprule
Engine path & Exercised & How \\
\midrule
Message store append & yes & \texttt{add()} appends each session's messages, unchanged \\
Summary DAG write & partly & one depth-zero summary per session from a deterministic function (first 1,200 characters), no source ids \\
Summarizer, escalation, compaction, assembly & no & none runs \\
Chunk and summary embeddings & yes & local bge-small; on OmniMemEval the adapter passes its default \texttt{conversational} policy to the engine, which embeds every non-empty user and assistant turn; behind the gateway, for AML, the policy is \texttt{full}, every message embedded (Table~\ref{tab:adapter-config}) \\
\texttt{lcm\_recall}: full-text, summary-vector, chunk-vector arms, fusion & yes & called by \texttt{search()} through a stand-in engine \\
Result cap & adapter-set & smaller of requested top-$k$ and the cap (25) \\
Rerank, assertions, other opt-in families & no & configuration defaults (off) \\
Lineage walks, summary-to-source expansion & no effect & summaries list no sources \\
Host hooks and host ingest path & no & the adapter writes without a host \\
\bottomrule
\end{tabular}
\end{table}

\paragraph{The evaluated treatment.}
The leaderboards scored full-text search plus bge-small chunk and summary vectors, fused by \texttt{lcm\_recall}, over raw messages and one deterministic summary per session (Table~\ref{tab:adapter-paths}).
This is neither the LCM design~\cite{ehrlich2026lcm} nor the plugin release alone.
No summarizer, compaction pass or host hook runs, and the adapter sets its own summary construction, chunk policy, rendering and cap.
The adapter adds no speaker labels to the message hits it returns; its session summaries carry role prefixes.
On LoCoMo, the harness itself prefixes each stored message with its speaker's name, for every backend that takes its default ingestion branch.
No record gives per-arm hit counts for the published rows, so we cannot say which arm delivered the evidence.
Section~\ref{sec:lessons} reports delivery on development splits.

\paragraph{OmniMemEval.}
Table~\ref{tab:omnimemeval} gives the rows as the upstream results page reproduces them~\cite{memtensor2026omnimemevalresults}.
Beside them is a nominal standard error for each LCM-X score.
The standard error treats questions as independent.
For BEAM it is the page's per-question standard deviation over $\sqrt{n}$ (1.74 at 100K, 2.83 at 10M); for judged accuracy it is $\sqrt{p(1-p)/n}$, one 0/1 outcome per question~\cite{miller2024adding}.
The BEAM leads of 1.08 and 3.57 points, among reproduced scores, are about 0.6 and 1.3 times these standard errors.
The 2.20-point LongMemEval gap to MemOS~\cite{li2025memos} is about 1.5 times LCM-X's standard error of 1.50.
The LoCoMo gap is 10.00 points, and the PersonaMem-v2 and HaluMem gaps exceed six.
Each standard error describes one system's mean, not a gap.
For a same-question difference, pairing would narrow the standard error when the two systems' per-question outcomes covary positively.
Clustering may also change it, since BEAM's questions share 20 conversations at 100K and 10 at 10M~\cite{wang2026mnemon}; positive covariance within a conversation would increase it.
Without paired per-question outputs for the other systems, we cannot tell from these data which effect is larger or whether any gap exceeds sampling variation.
Repeat counts are unknown for every row but BEAM 10M (Appendix~\ref{app:bench-omni}), and the backends ran their own configurations with answer-stage contexts that, for LCM-X alone, range from 1,659 to 11,926 tokens per question, so the table describes placements, not a controlled comparison.

\begin{table}[tbp]
\centering
\small
\caption{OmniMemEval user-memory rows for LCM-X (contributor-run, accepted upstream; results page at commit 8d1ff339). LongMemEval was also used in development (Appendix~\ref{app:bench-omni}), so its row is not a held-out result. ``SE'' is a nominal standard error of LCM-X's score, with questions treated as independent, not of the gap. Ranks count only reproduced scores. ``Gap'' is to the next reproduced score when LCM-X leads and to the leader otherwise. $^{s}$Sums of the upstream category tables, not completed-row counts, so no standard error is given. Row provenance: Appendix~\ref{app:benchmarks}.}
\label{tab:omnimemeval}
\begin{tabular}{@{}lrrrrrr@{}}
\toprule
Benchmark & Qs & LCM-X & SE & Rank & Gap & Ctx tok/q \\
\midrule
LoCoMo        & 1,540         & 78.83 & 1.04 & 5/15 & $-10.00$ & 1,659 \\
LongMemEval   & 500           & 87.00 & 1.50 & 2/13 & $-2.20$  & 5,164 \\
BEAM 100K     & 400           & 71.84 & 1.74 & 1/12 & $+1.08$  & 11,926 \\
BEAM 10M      & 200           & 63.32 & 2.83 & 1/12 & $+3.57$  & 9,625 \\
PersonaMem-v2 & 5,000$^{s}$   & 33.96 & --   & 8/13 & $-6.62$  & 3,534 \\
HaluMem       & 3,467$^{s}$   & 81.68 & --   & 5/13 & $-6.98$  & 1,985 \\
\bottomrule
\end{tabular}
\end{table}

Mnemon~\cite{wang2026mnemon} reports five of these benchmarks under a different grader and a different BEAM rubric; its scores are not comparable with these rows and are given in Appendix~\ref{app:bench-omni}.
The HaluMem leader is listed as EverOS.
The results page~\cite{memtensor2026omnimemevalresults} attributes EverOS's published reference results for LoCoMo, LongMemEval and PersonaMem-v2 to the EverMemOS paper~\cite{hu2026evermemos} and its HaluMem reference result to EverMind's site.
We do not assert that the two names denote one system.

\paragraph{AML Cycle 2.}
Both AML entries ran the v0.28.0 engine through this adapter behind the project's gateway, with a local bge-small embedder where AML's Open-source Methods division requires text-embedding-v4, a deviation the project disclosed to AML~\cite{lcmx2026repo,aml2026docs}.
AML's coding benchmark, CAMBench Coding, runs 150 software-engineering tasks under relevant and noisy memory conditions, for 300 scored attempts, and AML's standard quota allows at most two Full runs per AML key and track~\cite{aml2026docs}.
On the 20-entry Coding Memory board of that division, the entry ranked fourth with 60.67\% resolved, 0.33 points behind third and 2.66 behind first~\cite{aml2026cycle2results}.
Treating the 300 attempts as independent, the nominal standard error of LCM-X's score is 2.8 points ($\sqrt{p(1-p)/300}$ at 60.67\%).
It is not a standard error of either gap, and clustering the two attempts on each of the 150 tasks may change it.
AML publishes no uncertainty estimates for this cycle, and the standard errors here are our own.
Without per-attempt outcomes for any entry, we cannot tell from these data whether the gaps exceed sampling variation.
On the 89-entry Textual Memory board of the same division, it ranked 65th with 54.49~\cite{aml2026cycle2results}.
The three AML pages we read give no formula for that Overall, and none of four simple averages of the published capability and leaf scores reproduces it (ancillary file anc/aml-textual-overall-formula.md).
These public aggregates do not support a standard error for Overall. In a public issue on AML's repository, a reply written for the organising committee says that small score differences between adjacent ranks are not automatically read as statistically significant, and that the committee will consider publishing more detail on aggregation~\cite{aml2026issue30}.
AML states that each track has a distinct task and metric contract and that scores are not comparable across tracks. We have not identified the cause of the difference in our placements.
The code shows two adapter limitations that reach only the Textual path: unlabelled speakers on message hits, and an engine cap of 25 results where the gateway asked for 100.
No run measured their effect (ancillary file anc/aml-adapter-defects.md).
Table~\ref{tab:aml} and the remaining limitations and design choices are in Appendix~\ref{app:benchmarks}.

\paragraph{What these results can and cannot say.}
These results place one retrieval configuration over raw messages on public boards.
They do not test the summary DAG or the occurrence contract of Section~\ref{sec:contract}, and no number here is comparable with the LCM paper's OOLONG results~\cite{ehrlich2026lcm}.
Separating what this configuration adds over plain chunk retrieval needs a same-embedder raw-chunk baseline and a no-memory control at matched evidence tokens (Section~\ref{sec:limitations}).

%% file: sec7-lessons.tex
\section{Measurement lessons}
\label{sec:lessons}

This section draws on the public finding notes of the project's own harnesses (\texttt{bench/FINDING-}\textit{id} in the repository~\cite{lcmx2026repo}, at main 8678f481) and on evidence-delivery runs published under \texttt{anc/evidence-delivery/} (Table~\ref{tab:lessons-runs}).
The harnesses use their own answerer and judge and score all 1,986 LoCoMo questions, so their scores are not comparable with the rows of Section~\ref{sec:benchmarks}.

\subsection{Evidence delivery as a separate measurement}
\label{sec:lessons-delivery}

A lossless store keeps evidence; it does not guarantee that the evidence reaches the model, as the LCM paper notes~\cite[p.~2]{ehrlich2026lcm}.
An accuracy score mixes undelivered evidence with delivered evidence the reader did not use.
The project's development notes show the pattern: accuracy fell with the share of a question's answer turns among the top 25 hits, and adding the gold turns to the reader's prompt also fixed answers whose evidence was already complete (Appendix~\ref{app:bench-harness}; several of these notes do not state the build or the models, so we treat them as exploratory).
So some answers are wrong although every labelled turn was among the top hits, and the gradient stays a correlation.

We therefore score delivery alone, with no reader or judge, using public scorer code in the OmniMemEval fork~\cite{lcmx2026evidencedelivery} (ancillary file anc/evidence-delivery/METRIC.md).
The quantity is not new: recall of labelled evidence has been measured at the retrieval stage and at the reader's context~\cite{wu2024longmemeval,roshchupkin2026evidence} (Section~\ref{sec:related-benchmarks}). Ours matches gold text in the delivered context itself, cut to a token budget, so it needs only the text that a system hands the reader.
A gold turn counts as delivered when its whitespace-collapsed text is a case-sensitive substring of the delivered context cut to its first 4,096, 8,192 or 16,384 tokens.
A lenient mode matches gold over 300 characters by any 300-character window.
Because it matches text, exact mode credits only the complete gold string and lenient mode a retained 300-character window; a paraphrase scores nothing in either, and a match does not show that the text came from the labelled turn.

It reports item recall on development splits fixed by hashing ids.
We checked it both ways on LongMemEval-S dev (196 questions, 364 gold turns).
Re-searching a recorded run's stores reproduced its 321 delivered turns at 4k exactly; top-$k$ 1 gave 93, and an empty store gave 0 in every row (anc/evidence-delivery/lme-dev.md).
An A/A$'$ pair (two runs on identical code) had no discordant question, and seven arms over two engine builds, two adapter versions and three harness commits agreed in every row.

Table~\ref{tab:delivery-summary} gives the item recall on the three development splits.
On PersonaMem-v2 the other budgets and modes gave 0.388 to 0.392, and the \texttt{sensitive\_info} category delivered none of its 509 gold turns at 16k (Section~\ref{sec:lessons-data}).

\begin{table}[tbp]
\centering
\footnotesize
\caption{Evidence delivery on development splits: gold turns whose text was matched in the delivered context, and item recall. LongMemEval-S rows are at 4k tokens in exact mode (``strict'' in the ancillary files); the LoCoMo counts are the same at every budget and mode; PersonaMem-v2 rows are lenient mode at 8k and 16k tokens. Sources: ancillary files under anc/evidence-delivery/.}
\label{tab:delivery-summary}
\begin{tabular}{@{}lrrrr@{}}
\toprule
Split and group & Questions & Gold turns & Matched & Item recall \\
\midrule
LongMemEval-S dev, all & 196 & 364 & 321 & 0.88 \\
\quad multi-session & 44 & 117 & 88 & 0.75 \\
\quad single-session assistant & 26 & 26 & 26 & 1.00 \\
\quad control: top-$k$ 1 & 196 & 364 & 93 & -- \\
\quad control: empty store & 196 & 364 & 0 & -- \\
LoCoMo dev (two conversations), all & 233 & 316 & 225 & 0.71 \\
\quad single-hop & 130 & 135 & 111 & 0.822 \\
\quad open-domain & 8 & 16 & 1 & 0.063 \\
PersonaMem-v2 dev, all & 1,930 & 5,813 & 2,286 & 0.393 \\
\quad without \texttt{sensitive\_info} & -- & 5,304 & 2,286 & 0.431 \\
\quad \texttt{sensitive\_info} & 213 & 509 & 0 & 0 \\
\bottomrule
\end{tabular}
\end{table}

The metric is a coverage proxy, run on the builds of Table~\ref{tab:lessons-runs}. Its controls ran on LongMemEval-S only: the LoCoMo and PersonaMem-v2 runs had no top-1 or empty-store arm.
On PersonaMem-v2 the 8k and 16k budgets gave the same counts in every row, so the larger budget delivered no further gold turns there. Six of its categories delivered 25\% to 78\% of gold turns that the histories do contain, and we have not separated retrieval misses from matching misses in them.
Its per-question outputs contain dataset text and stay unpublished.
It cannot score BEAM 100K or HaluMem, whose gold is answers or memory points rather than dialogue turns.
Very short gold can match unrelated text, but two of the dev splits hold few gold turns under 20 characters (0 of 364 on LongMemEval-S; 3 of 5,813 on PersonaMem-v2); LoCoMo's lengths were not recorded.

\subsection{Placebo (A/A$'$) reruns}
\label{sec:lessons-placebo}

Rerunning identical code is a cheap control.
On the full LongMemEval harness (note F26), a recorded run scored 444 of 500 and an identical-code rerun 442, yet 18 questions (3.6\%) changed outcome.
Three LoCoMo pairs (F48, F60, F61) disagreed on 3.47\%, 3.58\% and 4.13\% of 1,986 questions. F61's two runs were about 110 hours apart (Appendix~\ref{app:benchmarks}; anc/locomo-pairs-provenance.md).
Yet the three pairs' aggregates differed by 15, 7 and 6 questions (0.76, 0.35 and 0.30 points).
On a 100-question slice enriched with 56 previously failed questions, a repeat moved the score from 44 to 50 (F24), and five of nine questions a code change fixed also flipped in a placebo arm (F26).
Categories move more.
In the F61 pair, multi-hop scored 71.65\% and 74.77\%, a 3.12-point difference with no code change.
When several per-category contrasts are tested on such pairs, the family of comparisons has to be stated and multiplicity accounted for.

Our pairs cannot separate the answerer, the judge, provider routing and retrieval.
In Chanhnourack's audit~\cite{chanhnourack2026auditing}, re-judging the same LongMemEval-S answers changed three labels.
If our judges varied as little, most of our flips would arise upstream of the judge, but we have not re-judged frozen answers (Section~\ref{sec:limitations}).
These rates describe our pipelines, not a noise floor of memory benchmarks.
A discordance rate is neither a standard error nor a threshold for gains.
Following Miller~\cite{miller2024adding}, we recommend clustered standard errors (by conversation, history or persona) and paired per-question differences.
We add that arms should run in interleaved blocks, not against an earlier recorded run.

\subsection{Silent benchmark-harness failures}
\label{sec:lessons-silent}

Development runs exposed silent truncation and large changes in which retrieval arms supplied hits, without any error; their effects on answer scores were not isolated.
In the F48 LoCoMo run, the full-text arm delivered 3 of 49,650 hits because a prose-mode setting, off by default, was never set (note F49).
In a replay over 41 gold turns that an earlier run had missed (note F46), turning it on recovered 22, yet the prose-mode pair (F60) still missed its 56.1\% pass bar.
In that earlier run, 5.7\% of delivered results were cut to 300 characters while flagged \texttt{content\_truncated=false} (F46).
After product commit 2edb8fc, 12,499 of 12,500 delivered LongMemEval hits came from the chunk arm, against a roughly even split before (F37).
The leaderboard adapter path had unflagged limitations of its own (Section~\ref{sec:benchmarks}, Appendix~\ref{app:benchmarks}).
We recommend publishing with every run the engine paths it exercised and the delivered hits per retrieval arm, and treating a sudden change in that profile as a failed run until explained.

\subsection{Benchmark data validity}
\label{sec:lessons-data}

A memory system can deliver only the evidence that the benchmark history contains.
An LCM-X contributor filed a public issue on PersonaMem-v2~\cite{jiang2025personamem} (\url{https://github.com/bowen-upenn/PersonaMem-v2/issues/10}).
It reports that the evidence snippets of the 511 \texttt{sensitive\_info} questions are missing from the chat histories.
Of 1,244 snippet turns, 4 appear in the 32k histories and 4 in the 128k ones, each a 3- or 4-character turn matched inside a longer message.
Our own count agrees: in the dev split, 1 of the category's 509 gold turns appears verbatim in the ingested 32k histories, against 99--100\% in every other category (anc/evidence-delivery/pmv2-dev.md).
The issue also reports a snippet-to-query distance of 0 for 508 of the 511 rows, a value never seen elsewhere.
The dataset defines this field as the tokens between snippet and final query.
A 0 could therefore mean the evidence sits in the query turn, absent from the history by design.
The generator code we inspected speaks against this.
A found snippet always gets a positive distance, because the count includes the snippet itself.
Every failure path, including ``Snippet not found in chat history'', returns 0.
The code drops rows with distance 0 except in \texttt{sensitive\_info} (ancillary file anc/SOURCES.md, PI).
So 0 marks a snippet that was not found, which supports the issue, though we have not verified that this generator commit produced the published data.
The issue's count uses verbatim matching. It also reports low word overlap: for 1,238 of the 1,240 missing turns, the most similar message in the same history has a token-set Jaccard similarity below 0.5. So the turns are absent as text. Whether their information appears elsewhere in other words was not checked. On 1 December 2026 the issue was open with no maintainer reply.
This limits what snippet-recall scores on that category can mean; whether retrieval of other passages supports its answers remains open. We recommend reporting PersonaMem-v2 with and without the category, as above.

%% file: sec8-limitations.tex
\section{Limitations and planned work}
\label{sec:limitations}

\paragraph{Measured for this report.}
On 1 December 2026, read-only, with no external model inference (the gateway runs called only a scripted local stand-in for the model): on the v0.30.4 tag, with the CI host stub in place of a real Hermes host, the checks of Table~\ref{tab:reruns} and the contract traces; the attribution on a full clone; live issue states; attached release receipts; and three scripted runs of v0.30.4 inside a real Hermes 0.21.5 gateway (ancillary folders anc/receipts-v0.30.4, anc/traces, anc/attribution, anc/issues, anc/realhost).
The one exception is the storage audit of v0.30.4 and v0.30.3 inside Hermes 0.21.5, run on 4 December 2026 after a first run, begun on 3 December, that is not counted: a live model, gpt-6-luna at medium effort, answered its turns, so it used external model inference and is not deterministic (Section~\ref{sec:evidence-audit}).

\paragraph{Not measured.}
A storage audit of v0.30.1 or v0.30.2; in the storage audit of v0.30.4 and v0.30.3, a second host build, a second model, more than one counted run per arm, and its reconstruction metric, for which the audit kit has no instrument (Section~\ref{sec:evidence-audit}); compaction in any benchmark row (the adapter runs none; Section~\ref{sec:benchmarks}); a matched-budget baseline; agreement of host message ids with content rules; tool rows, compaction and hosts with message uids in the real-gateway runs of the contract's cases (Section~\ref{sec:evidence-traces}); compaction wait on a native host.
A storage-level check of the summaries' source links, made after the verdict, is in Section~\ref{sec:evidence-audit}; it is not a reachability measurement.
This section collects what the evidence cannot show.

\paragraph{Independence.}
Apart from AML's platform-side answering and scoring, every result here was run or caused by the author, who maintains the system under test.
Upstream acceptance of the OmniMemEval rows records their provenance; it is not an independent rerun.
The finding notes of Section~\ref{sec:lessons} are the project's working records, written during development rather than as a pre-registered study.
Several omit the build or models (Table~\ref{tab:lessons-runs}).

\paragraph{Controls.}
For the benchmark rows we ran no no-memory, shuffled-history or same-embedder raw-chunk baseline; only the 60-question harness comparison M12 has a shared control without the project's memory (Appendix~\ref{app:benchmarks}).
We did not measure how the local bge-small embedder, used where AML's division requires text-embedding-v4, affects either AML score.
We therefore cannot say how much a reader answers without the history, or what the evaluated configuration adds over plain full-text plus bge-small chunk retrieval.
Equal top-$k$ is not an equal evidence budget, because hit lengths, rendering and truncation differ across systems, and no leaderboard run matched evidence tokens across systems.
None of our runs was audited for leakage, and some of the benchmarks we report were also used in development (Appendix~\ref{app:benchmarks}).

\paragraph{Losslessness evidence.}
The storage audit of v0.30.4 and v0.30.3 covers one host build and one model, which was live and so not deterministic, with one counted run per arm (Section~\ref{sec:evidence-audit}).
The pinned audit, the version fixed before the counted run, printed FAIL on both arms, on 3 pairs of rows of v0.30.4 and 2 of v0.30.3, so what we report about the prompts as sent, a distinct stored match for each, rests on a hand check of those five rows and on a send-by-send check of the driver's prompts against its log, both made after the verdict was known, not on the audit's printed verdict.
It is a statement about the prompts as sent: it leaves the literal FAIL in place, and for 447 of the 932 prompts per arm it cannot exclude that a copy of an earlier identical text stands in for the later send (Section~\ref{sec:evidence-audit}).
The audit version and the driver were themselves corrected after the first run, whose output we had read (Section~\ref{sec:evidence-audit}).
One further positive control of the audit, which needs an externalized payload file, was not run, because the run left none.
The pasted prompts that the driver sends before each compaction request are synthetic text.
In the counted run, 18 compaction passes on v0.30.4 and 7 on v0.30.3 ended without publishing a summary, each logged with the reason \texttt{publication\_invariant\_conflict}, a class that the project maps to three issues (\#1555, \#2014, \#2450), each open on 5 December 2026; the audit's counts above come from these same runs.
The other new checks in this report use stub hosts, except three scripted runs inside a real gateway, which cover twelve short text chats on one host build, with no tool rows and no compaction (Section~\ref{sec:evidence-traces}); the release's own receipt reports a live soak of rc1 on seven host builds, which the release decision rests on (Appendix~\ref{app:releases}).
Sections~\ref{sec:evidence} and~\ref{sec:contract} bound what each seed, state machine and trace can show.
Five trace variants show v0.30.4 leaving out a reply that changed and arrived without a timestamp, the documented current behaviour (\#7). They ran on a stub host and give no rate. On the real gateway, the paths we drove did not reach that loss (Section~\ref{sec:evidence-traces}, Appendix~\ref{app:traces}).
Whether any real Hermes path produces that sequence was not traced.

\paragraph{Latency and cost.}
The turn-thread compaction wait is unmeasured.
The benchmark adapter never compacts (Section~\ref{sec:benchmarks}), and we have not checked whether the v0.30.4 soak logs record it.
Our only ingest and search timing is indicative, from development splits on one shared server.
There, a main-branch build's ingest took 1.69 times as long as v0.28.0's on LoCoMo (medians of three interleaved rounds per build).
On PersonaMem-v2 it took 1.92 times as long (arms running side by side with other jobs).
The same build's median LoCoMo search call took 130.0 against 70.1\,ms (per-call medians over two plain rounds per build, pooled, 932 calls per build).
No v0.30.x build was timed (ancillary file anc/timing-l0.md).
We report no token or cost accounting for ingest or answering.

\paragraph{Hosts and comparisons.}
Only Hermes Agent receives compaction.
The Claude Code package captures sessions and recalls read-only, and Codex gets read-only recall, so nothing here measures LCM-X inside those hosts.
As of 1 December 2026, no current comparison with lossless-claw~\cite{martianengineering2026lossless} exists: its last system-level run was on v0.24.8 and is not reported.

\paragraph{Planned work.}
The author's run specification lists runs not yet made as of 1 December 2026: LongMemEval and LoCoMo on v0.30.4 with repeats, a full-text-only ablation of the semantic arms and a no-memory diagnostic, analysed with paired, cluster-aware intervals; and ingest, search, answering and judging time with token and cost accounting through the benchmark adapter, which does not compact (Section~\ref{sec:benchmarks}).
To these we add a confirming storage audit, with the reading of host-appended text fixed before the run, more than one run per version and a second host build; a same-embedder raw-chunk baseline at matched evidence tokens; a measurement of the compaction wait on a native Hermes host, which needs its own instrument and is not in the specification; re-judging the frozen answers of one A/A$'$ pair, to separate judge from pipeline variation (Section~\ref{sec:lessons-placebo}); the agreement rate between host uids and content rules per host build, which needs host data; and, for PersonaMem-v2, top-1 and empty-store arms for the delivery metric, a rerun of the issue's script by someone outside the project, and the maintainers' reading of the issue (Section~\ref{sec:lessons-data}).

%% file: sec9-conclusion.tex
\section{Conclusion}
\label{sec:conclusion}

This report asked what it takes to show that a memory plugin inside another agent's harness loses no message and stores no silent copy.
Our answer is a definition and an audit: an occurrence contract (Section~\ref{sec:contract}) and evidence sorted by what each class can show (Section~\ref{sec:evidence}).
On LCM-X v0.30.4 against a stub host, the contract's cases confirmed the documented loss of a reply that changes and arrives without a timestamp (\#7), and across three runs covering twelve distinct short text chats on a real Hermes gateway 124 of 128 final host rows matched a stored row by role, text and timestamp and four outside deliveries matched within joined rows, while seven of the nine chats with a retry, an undo or an outside delivery left visible second copies of earlier replies (Section~\ref{sec:evidence-traces}).
The pinned audit printed FAIL on both versions: 3 and 2 host rows reported missing, each paired with a stored row reported as a silent extra copy. Checks made after that verdict explained all five pairs (the host had appended its own text to a paste that the store holds once) and found a distinct stored match, by conversation, text and call window, for each of the 932 prompts sent on each arm. For 447 of them per version the check could not exclude substitution by a copy of an earlier identical text, and the literal comparison with the host's rows still fails on the five pairs (Section~\ref{sec:evidence-audit}).
The audit covers one host build, one model and one counted run per arm, with synthetic pasted prompts.

The historical benchmark rows cannot stand in for that audit: they ran no compaction and no host ingest path, and are end-to-end scores of a configuration that retrieves over raw messages and a 1,200-character prefix of each session (Section~\ref{sec:benchmarks}).
Their BEAM leads, among reproduced scores, are of the same order as the nominal standard errors of our own means.
For memory benchmarks generally, we recommend publishing the following before differences of a few points are read as gains:
\begin{itemize}
\item the paths an adapter exercises;
\item per-arm delivery counts with good, partial and empty controls, where the benchmark has turn-level gold text;
\item per-question outputs that allow paired comparison;
\item identical-code reruns analysed per question;
\item and checks that gold evidence exists in the data.
\end{itemize}

%% file: statements.tex
\section{Statements}
\label{sec:statements}

\paragraph{Data and code availability.}
LCM-X is public under the MIT licence at \url{https://github.com/electricsheephq/lcm-x}.
This report cites main at 8678f481 unless it names a tag or commit.
The receipts of each release are attached to its GitHub release.
The benchmark adapter and the evidence-delivery scorer are in the Apache-2.0 OmniMemEval fork at \url{https://github.com/electricsheephq/OmniMemEval} (adapter at commit 16264031, scorer on branch r1-measure at 752a81b2).
The fork's upstream is \url{https://github.com/MemTensor/OmniMemEval}.
The arXiv ancillary files (anc/, indexed by anc/README.md) hold the figures this report takes from the author's project records.
These are the evidence-delivery definition, runs and results, timing, the AML entry manifest and adapter limitations, the rerun pairs, and the attribution script and its output.
For the 1 December 2026 checks, the files also hold the v0.30.4 test reruns with their inverse patches and scripts, the trace driver and its report, and the issue states and release-asset inventory.
For the storage audit of 4 December 2026, the file anc/audit-v0.30.4/RESULTS.md holds the design, the counts of both runs, the positive controls and the hand-checked rows.
For figures taken from public code, release notes, finding notes and web pages, anc/SOURCES.md gives the commit and line and, where it says so, quotes the lines.
The files anc/aml-docs-capture.md and anc/aml-results-capture.md quote the AML documentation and results pages.
The files anc/SOURCES.md and anc/README.md also name the figures for which no public source could be made.
The ancillary files hold definitions, counts, rates, question ids, commit ids, scripts, patches and test logs.
They hold no benchmark dataset text and no real or benchmark conversation text; the only dialogue is the synthetic text written for the occurrence-contract traces.
They also hold no host paths, no personal names beyond the account names in public repository URLs and the cited dataset authors, and no data from a live deployment, whose store appears in this report only as counts.
Not released: per-question delivery outputs and search results, which contain dataset text; AML evaluation data, which AML's terms do not let participants redistribute; and AML-issued run identifiers, at AML's request.
The benchmark datasets are not redistributed.
We read their licences on 1 December 2026 and record them with their sources in anc/NOTICE.md.
They are MIT for LongMemEval, CC BY-NC 4.0 for LoCoMo, MIT for BEAM's code and CC BY-SA 4.0 for its data, CC BY-NC-ND 4.0 for HaluMem, and CC BY 4.0 on PersonaMem-v2's dataset card, whose repository states no licence.
We draw no conclusion here about how they apply to the derived counts and ids we publish.

\paragraph{Generative-AI use.}
Drafting, checking and reviewing used Claude and GPT models; the author verified every claim and is responsible for the content.

\paragraph{Funding.}
This work received no external funding.

\paragraph{Competing interests.}
The author maintains LCM-X, the system this report evaluates, and the OmniMemEval fork that holds its benchmark adapter, and ran or caused every result reported here except AML's platform-side answering and scoring.
The author's team contributed LCM-X's OmniMemEval rows to the upstream results page, and an LCM-X contributor filed the PersonaMem-v2 dataset issue that Section~\ref{sec:lessons} discusses.
In Hermes Agent, the host this report discusses, the merged PR \#126687 gives newly persisted messages a durable id, and older rows one as a backfill reaches them.
It was salvaged from our PR \#126307.
The author's team is the second-largest contributor by commits (86) to lossless-claw, an implementation of LCM that this report discusses as prior work.
The author declares no other competing interests.

\paragraph{Acknowledgements.}
We thank Clint Ehrlich and Theodore Blackman, the authors of the LCM paper, whose design LCM-X builds on; Josh Lehman and Martian Engineering for lossless-claw; and Stephen Schoettler for hermes-lcm, from which LCM-X was forked. By commit count he is still the second-largest contributor to LCM-X's history (GitHub, 2 December 2026). We also thank the LCM-X contributors (listed on the project's GitHub contributor page), the AML organisers, the Hermes Agent maintainers, and Martin Atrin for extensive testing and beta use of LCM-X, his pull requests, and his review of this report.

%% file: appA-attribution.tex
\section{Versions, sources and attribution}
\label{app:attribution}
\label{app:versions}

Table~\ref{tab:versions} gives the release, commit or source state that each part of this report describes.

\begin{table}[tbp]
\centering
\footnotesize
\caption{LCM components~\cite{ehrlich2026lcm} and their LCM-X counterparts at main 8678f481. ``Before'' and ``after'' refer to the fork point of 6 August 2026 (Section~\ref{sec:lineage}).}
\label{tab:lcm-map}
\begin{tabular}{@{}P{0.30\linewidth}P{0.42\linewidth}P{0.20\linewidth}@{}}
\toprule
LCM component (page) & LCM-X counterpart & Status \\
\midrule
Immutable store (p.~2) & SQLite messages table with FTS5; opt-in redaction, ignore patterns and cleanup & Same split; SQLite, not PostgreSQL \\
Summary DAG, leaf and condensed (pp.~2, 9--10) & \texttt{summary\_nodes} with typed source ids & Same; before fork \\
Three-level escalation (p.~4) & Same three levels & Same; before fork \\
Soft and hard thresholds, async compaction (pp.~3--4) & One threshold; turn-thread compaction; background leaf preparation off & Differs \\
Large-file handling (pp.~3, 10) & Externalized payloads with stable references and stubs & Similar; before fork \\
\texttt{lcm\_grep}, \texttt{lcm\_describe}, \texttt{lcm\_expand} (p.~10) & Same names, 13 further tools & Extended; 15 of 16 declared at the fork point \\
Embedding index, not built (p.~3) & Summary and chunk vectors, fused recall & Added before fork \\
\texttt{llm\_map}, \texttt{agentic\_map} (pp.~5, 10--11) & None & Absent \\
\bottomrule
\end{tabular}
\end{table}

\paragraph{Attribution.}
Section~\ref{sec:system} sorts 33 features by whether they predate the fork of 6 August 2026 (Section~\ref{sec:lineage}); 19 do.
For each feature, a script takes one predicate, a file path or an identifier, and finds the earliest commit in the full public history that adds the file or first introduces the identifier. A feature counts as ``before'' when that commit is an ancestor of the fork point.
A row therefore shows where a file or identifier first appears, by a predicate that the author chose. It records ancestry, not authorship, and it does not show that the feature worked at that commit.
For six rows the earliest commit adds only a schema, store foundation, plumbing or skeleton.
Cross-session recall, with its verbatim chunk arm and weighted fusion, the exact-evidence tools and the assertion store also predate the fork (ancillary file anc/appendix-attribution.md, Table A1).
Run on 1 December 2026 on a full clone of the public history (8{,}646 commits), the script reproduces every row.
The table of all 33 rows, the predicate and commit of each row, the recipe and its limits are in the ancillary file anc/appendix-attribution.md. The script and its full output are in anc/attribution/.

%% file: appB-releases.tex
\section{Release record: the v0.30.0 audit and the rule catalogue}
\label{app:releases}

The two tables behind Section~\ref{sec:evidence} stand in the ancillary file anc/appendix-release-record.md: the counts of the v0.30.0 storage audit (its Table R3) and the rule catalogue with its seed receipts (its Table R4).
The rest of the release record is in the ancillary file anc/appendix-release-record.md: the release gates as specified, how each release from v0.30.0 to v0.30.4 was qualified, the assets attached to the releases, the state of the named exceptions and known issues, the escaped losses and the known-issue counts.
Issue and pull-request numbers (\#N) refer to the public LCM-X repository~\cite{lcmx2026repo}. Issue states were read once, on 1 December 2026 between 10:47 and 10:48 UTC. The exception is \#7, read the same day for the traces of Appendix~\ref{app:traces}; that appendix also gives the stub-host setup of the \#7 traces and the Hermes facts traced from code. Issues \#1555, \#2014 and \#2450 were read on 5 December 2026 (Section~\ref{sec:limitations}).

\begin{table}[tbp]
\centering
\footnotesize
\caption{Checks rerun or re-read on 1 December 2026. Test runs used the tag trees with the CI host stub of v0.30.4 (rc8's own stub for the control), Python 3.12.15 and SQLite 3.53.1 on macOS arm64, in one process (the trace variants in child processes). The tests need no network, and none was configured, though isolation was not enforced. They make no model calls. The gateway row is the exception to this description: its runs used a real Hermes gateway and a scripted local stand-in for the model (setup in Appendix~\ref{app:traces}). They are not the project's CI (stub host: Section~\ref{sec:limitations}). A seed counts as detected when its binding test fails with the fix reverted and passes with it restored. Per-test outcomes, logs and the ported inverse patches are in anc/receipts-v0.30.4/; the issue and receipt checks are in anc/issues/.}
\label{tab:reruns}
\begin{tabular}{@{}P{5.6cm}P{2.2cm}P{6.6cm}@{}}
\toprule
Check & Tree & Result \\
\midrule
13 seed pairs, the repository's inverse patches (control) & v0.27.0-rc8 & 13 of 13 reproduce the recorded red and green counts \\
The same 13 seed pairs, inverses ported to moved code for this report (one applies unchanged) & v0.30.4 & 12 of 13 detected; I1's \#633 seed not detected; every seed-backed rule keeps at least one detected seed \\
Six rule-based state machines, nightly profile & v0.30.4 & 6 of 6 pass; 500 passing examples each, 0 failing \\
Two derived machines, generated controls and retry tests, nightly profile & v0.30.4 & 162 passed, 10 expected failures, 0 failed \\
Every test under \texttt{tests/invariants/}, CI profile & v0.30.4 & 6{,}529 collected: 5{,}577 passed, 0 failed, 137 skipped, 815 expected failures, 0 unexpected passes \\
Seven occurrence cases in 29 variants (Appendix~\ref{app:traces}) & v0.30.4 & every table row driven; 22 variants stored the predicted roles and texts in order (3 of them uid variants that wrote no uid bindings), 2 have no store clause to compare, and in the other 5 a changed reply that arrived without a timestamp was not stored \\
The project's own tests for issue \#7 (20 tests, outside the invariant suite) & v0.30.4 & 9 passed, 11 strict expected failures, 0 unexpected passes \\
Scripted runs inside a real Hermes 0.21.5 gateway: twelve text chats, three runs (Appendix~\ref{app:traces}) & v0.30.4 & 69 turns; no host row missing from the store, checked per occurrence; linked second copies of replayed replies after \texttt{/retry}, \texttt{/undo} or an outside delivery; after a \texttt{/retry}, again at a second \texttt{/retry} and at each of two later restarts; none in a chat with no such step \\
v0.30.0 audit counts against the audit's attached output & v0.30.0-rc6 & all nine published counts agree \\
\bottomrule
\end{tabular}
\end{table}

\paragraph{Seed-regression tests.}
\label{sec:evidence-seeds}
\label{sec:lossless-invariants}
The project keeps a catalogue of 14 rules, I1--I14. It counts a rule as enforced only when the rule has a seed-regression test. A test that merely names the rule is a ``lead'', and a gap closes only with such a test.
Nine rules are seed-backed and five are open gaps; one of the five, I4, has a detected seed beside an open residual (Table R4 of the ancillary file anc/appendix-release-record.md).
The 13 indexed receipts were recorded on 16 October 2026 against the v0.27.0-rc8 tag, before v0.30.0.
As a positive control, we first reran all 13 pairs on rc8 with the repository's own inverse patches, and each reproduced its recorded counts.
On v0.30.4 only I14's patch still applies. The other twelve needed new inverses, written for this report, that remove the same fix behaviour from code that has moved. The 13 binding test functions are byte-identical between the two trees.
Twelve of the 13 seeds are detected on v0.30.4, and every red run is an assertion failure, not a collection or import error.
The exception is I1's \#633 seed, a repeated identical message that was not stored a second time.
With the \#633 reservation removed, a filter added later by the fix for \#1403 still refuses the stale copy. So the repeat is stored, and the test stays green.
Removing both fixes turns the test red, as the receipt describes. But a two-fix inverse is not a seed for \#633, so on v0.30.4 that seed no longer binds. I1 keeps its detected \#1000 seed.
A detected seed shows sensitivity to one past defect, not coverage of its rule. The ported inverses are not the repository's reviewed receipts.

\paragraph{Property-based checks.}
\label{sec:evidence-pbt}
\label{sec:lossless-pbt}
Six rule-based state machines, written with the Hypothesis library~\cite{maciver2019hypothesis}, check an ordered occurrence list across append, compression, replay, rotation, host merge, gateway reset and restart. They compare role, content and tool-call structure after JSON normalisation with sorted keys.
On v0.30.4 each ran 500 passing examples with no failure at the nightly profile, at most 12 steps each. Generation is derandomized, so every run repeats the same 500 examples.
The whole invariant suite has no unexpected failure at the CI profile. But its 815 expected failures reproduce declared limits and open defects, so the result means those still fail as expected, not that they are fixed. Of the 815, 713 sit in one comparison-matrix test file.
The domain is the one the code states: four fixed message texts, a stubbed summariser, a distinct timestamp and uid on every generated row, and process-state loss rather than power loss. So the machines never generate an unkeyed re-send, and they cannot reach the loss that the traces of Section~\ref{sec:evidence-traces} show.
Inputs are kept out of the duplication-over-loss policy domain of PR \#259 and out of the shape of \#923. Five known-open shapes under three issues (\#503, three predicates of \#1286, \#849) are excluded, each paired with a strict expected-failure test.
Rule and step coverage were not measured.

\paragraph{Release record.}
\label{sec:evidence-releases}
\label{sec:lossless-results}
Before a GA tag, the release specification requires a candidate that passed the full campaign live; the specification is \path{bench/specs/RELEASE-READINESS-V1.md} in the repository. It lets a loss or duplicate shape that the previous GA also shows ship as a known issue, while added loss forces a respin.
A relative pass of this kind leaves a shared known loss a failure of the absolute goal.
Every release from v0.30.0 to v0.30.4 shipped with at least one specified row not run or not green, each disclosed in its notes (ancillary file anc/appendix-release-record.md, Table R1).
v0.30.0 added the audit above and a live soak judged lossless on seven host builds. One cell was rerun, under a rule written before the rerun, because its first attempt committed no compaction.
v0.30.1 limited GA to data-safety rows and shipped a duplicate of the first prompt on six of seven builds as known issue \#3013.
The gate missed one loss. After the host merged two user messages, the agent's first tool-calling reply was counted as stored but never stored in v0.30.0 and v0.30.1.
v0.30.2 fixed it and was qualified by a mechanism test without the full campaign. v0.30.3 was a disclosed hotfix qualified on synthetic stores.
For v0.30.4 the receipt reports a live soak of rc1 on seven host builds, 45 turns per cell, with 0 missing, duplicated or surplus rows.
Two of its bars were not green and were judged by class, and two duplicate shapes shipped as a v0.30.4-only exception (\#3102). So the release bar was met by a release decision over these results, not by a storage audit.
The Known issues section of v0.30.4 runs to 32 bullet lines, counted as lines, not distinct issues (the ancillary file anc/appendix-release-record.md classifies all 32 and gives the counts for v0.30.0 and v0.30.1). Three of them describe a loss from the store, and none of the three has a recorded frequency.
One duplicate shape has counts, from a synthetic test store of 704{,}695 messages. There, the first compaction pass after a restart stored rows a second time in a session whose list held 1{,}784 rows: 1{,}625 rows at the default setting and 580 with the host-uid mode \texttt{on} (\#1674). The notes say that nothing was lost. The issue itself reports the class on a deployed host (Section~\ref{sec:evidence-traces}), and our real-gateway runs reproduce it with three ordinary triggers. No source we read gives a rate for any shape on users' stores.

\subsection{Rule catalogue}
\label{app:releases-catalogue}

Table R4 of the ancillary file anc/appendix-release-record.md gives the 14 catalogue rules with their seed receipts, the v0.30.4 rerun described above, and the live state of the items each row lists as open.
The catalogue labels the nine seed-backed rows with a stronger status word than this evidence supports, so we write ``seed-backed''.
A further test checks the catalogue itself: ids are unique, every named test file exists, and every seed-backed row links a receipt.
The repository keeps 15 inverse patches, the 13 indexed pairs and two for gap rows. The gap rows I5, I11 and I12 were not rerun.
Two receipts state their own limits: I8's binds only a stub-token reservation defect, and I14's binds stale-generation rejection, not every transactional failure mode.
Two properties are declared best-effort and outside the catalogue: assembly does not always fit the window, and rollback to every older version with every feature on is not supported.

The catalogue at main lists 11 open items. Read live on 1 December 2026, four of them are closed (\#1179, \#1120, \#1157, and \#1222 as not planned).
So I7 and I12 no longer name an open item, while six of I1's seven and I4's residual \#1225 remain open. A closed issue is the tracker's label, and we did not check which release carries a fix.

%% file: appC-traces.tex
\section{Trace details}
\label{app:traces}

This appendix gives the setup of the traces in Section~\ref{sec:evidence-traces} and what their logs show. The driver script, its full printed report and machine-readable results with every stored row, relation, binding and per-hook event are ancillary files in anc/traces/. The per-variant tables (setup, hook counts, stored rows and verdict for each of the 29 variants) are in the ancillary file anc/traces/VARIANTS.md. The last part of this appendix describes the run inside a real gateway (ancillary folder anc/realhost/).

\begin{table}[tbp]
\centering
\footnotesize
\caption{The occurrence contract on seven traced cases. Specified outcomes are read on main at \texttt{8678f481}; ``design'' marks rules that do not decide in v0.30.0--v0.30.4. Observations are from the v0.30.4 tag, through the real ingest hook (setup in Appendix~\ref{app:traces}). Audit-counting clauses were not executed. $u_i$, $a_i$: user and assistant rows; $t$: host timestamp.}
\label{tab:occurrence-traces}
\begin{tabular}{@{}P{1.6cm}P{3.3cm}P{4.8cm}P{5.5cm}@{}}
\toprule
Case & Views handed to the hook & Specified outcome & Observed on v0.30.4 \\
\midrule
Replay & turn 1: $[u_1,a_1]$; turn 2: $[u_1,a_1,u_2,a_2]$, with $u_1,a_1$ at their first $t$ &
  4 occurrences; $u_1,a_1$ in view 2 are observations; (design) a replay with an unchanged stamp writes only the view record &
  agree in 6 variants (repeated call, restart, compaction, rotation): no row stored twice \\
Equal text & $u_3=$ ``ok'' and $u_5=$ ``ok'', each with its own $t$ &
  both stored; the audit counts a repeat by its own $t$ &
  agree in 5 variants, one unstamped \\
Restamped copy & a carried or re-presented row with a new $t$ &
  (audit) counted as expected, so a missing copy shows as a false alarm: specified, not executed &
  no store clause: rotation stored copies linked by \texttt{possible\_replay\_of}; an in-place restamp stored a second copy with no relation \\
Undo, resend & $[\dots,u_4,a_4]$ undone, then $u_4'$ with $u_4$'s text and a new $t$ &
  $u_4,a_4$ not expected; LCM-X keeps its copies; $u_4'$ is new; (audit) copies excused when stamps match: specified, not executed &
  agree in 3 variants: copies kept with host stamps, $u_4'$ and reply stored \\
Composite & two host rows merged before or after storing &
  (audit) the row carries both: specified, not executed; (design) parts bound, only the remainder stored &
  agree in 2 variants: when the hook sees only the merge, one stored row holds both texts; when the parts were stored first, the merged row is not stored and two \texttt{composite} relations bind it to them \\
Unkeyed re-send & no uids or $t$; last exchange re-sent in place, view length unchanged &
  open; (design) an identical row is taken as a replay, a disclosed limit &
  identical re-sends: replays (2 variants, agree); same user text, new reply: reply never stored (2 variants, differ from the design target) \\
\midrule
Mixed keys & user rows keep their $t$; replies replayed from the transcript carry none; the live reply has a $t$ (gateway-shaped). In one variant, taken from \#7, no reply has a $t$ &
  (design) a replayed row adds nothing; with no proof, store &
  a replay of text rows adds no row, also after a restart, and a reply replaced live is stored (4 variants, agree; one is a stamped control); a changed reply that arrives with no $t$ before the cursor is not stored (3 variants, differ from the design target: 2 gateway-shaped, 1 from \#7) \\
\bottomrule
\end{tabular}
\end{table}

\paragraph{The public record of \#7.}
This loss is not our discovery. Issue \#7 has been open since 13 August 2026. The project's test file for it (\texttt{tests/test\_issue\_7\_anchor\_audit\_unstamped.py}), which sits outside the invariant suite, holds 11 strict expected failures. Seven pin a replaced user row that has no timestamp, where our traces show the same loss for a reply; two concern a non-default setting. Run on the v0.30.4 tree, all 11 still fail as expected, and the file's other 9 tests pass.
The issue carries a user's report from a live host on v0.24.3: 1{,}300 stored rows for a session whose host history had 655 messages and, once duplicates were collapsed, 648 rows for the 655, so 7 were missing.
It also records the maintainers' finding that a view of new rows at the same length stores the stamped user rows and loses the unstamped replies. One of our variants copies that view and reproduces the result on v0.30.4.

\paragraph{What the public record already says.}
The duplicate class is the project's, not our finding. Issue \#1674 reports it on a deployed host: 110 second copies in one session, 293 duplicate rows with none lost at one later start, and four bursts of 475 to 487 already-stored rows in one day, with no user row among them.
Two of those four bursts came, the issue says, with no bind and no restart. Our runs do not explain them: our chats have no tool rows, which are about half of each burst. Issue \#1573 reproduces a closely related shape on a stub, with a new engine after a repeated suffix disappears from the host's view. It claims no live-host reproduction, and a later comment there notes that the reference host drops the stamps of assistant and tool rows, so that a driven run can reach the shape. Our runs reach that closely related shape in a real gateway process, on the supported gateway path, with three ordinary triggers. The platform's wire and the model were test doubles, so this is not a deployed host.
The maintainers write in \#7 that on Hermes the loss needs unstamped rows, ``which come only with no session database or a failed transcript write''. For the rows that a turn adds, the runs agree: all were stamped. The design document names two Hermes routes to its widest case, \texttt{/undo} of every turn and \texttt{/retry} of a one-turn session, and says that with stamps every row is stored. We drove both, and every row was stored, with no copy. The replayed replies are a second source of unstamped rows.
On the CLI and ACP paths, restored history keeps its stored stamps, and from Hermes v0.21.6 newly persisted messages carry a durable \texttt{message\_uid} (Section~\ref{sec:system-identity}). Both are read from code, not measured. LCM-X v0.30.4 supports Hermes 0.21.3 and later, so it must handle rows without uids.

\paragraph{Setup.}
The code and environment, the path the driver takes through the plugin and the settings that were not product defaults are in the ancillary file anc/traces/RESULTS.md (``Environment'' and ``Path driven, and what we set'').
The host was the continuous-integration \texttt{ContextEngine} stub extracted from the v0.30.4 workflows. No real Hermes host and no auxiliary model client were present, so no model call was possible.
The driver executes the tree's plugin entry point and calls \texttt{register} with a minimal plugin context, following the pattern of the repository's identity-seed tests.
Every turn calls the \texttt{post\_llm\_call} hook with the view as \texttt{conversation\_history} and the agent's engine as \texttt{context\_compressor}. This is the host-supplied-engine path that the engine registry names for newer Hermes hosts.
The agent engine is a clone of the registered prototype, started with a context length of 200,000. In every trace, all ingests reached that engine and none reached the prototype.
Undo has no host callback, so the host only shortens its view. A restart is a real process exit followed by a new process on the same store.
The first reported run had 22 variants and took 18 seconds of wall-clock time. A later run of 29 variants, the same 22 and seven with stamped user rows and unstamped replies, took 37 seconds and gave the same rows and verdicts for the 22 (ancillary file anc/traces/RESULTS-v7.md).

\paragraph{When a variant counts as driven.}
Every variant passed four checks. Each child process exited with status 0, and its debug log contains no ingest error, skipped ingest, missing hook registration or blocked summariser.
The engine's recorded ingest diagnostics show 0 failures and an empty last error at the end of each process. After the first hook call, the stored row count equals the view length.
Every variant logs one warning in common: the stub has no \texttt{hermes\_cli} module, so the plugin falls back to its home-directory variable, which points at the trace directory. Five variants also log an identity-anchor warning (below). No log has an ERROR line.

\paragraph{Hermes stamps and uids, traced from code.}
The R6 variants exercised \#7 on the stub host with no keys, and the gateway-shaped variants with the key pattern that this paragraph describes. We read the Hermes code at the continuous-integration pin, Hermes 0.21.5 (\texttt{f97608f1}), without running it. So this paragraph is traced from code, not measured.
At the pin, rows appended during a turn are stamped with the current time (\texttt{append\_message}), and restored history keeps its stored stamps on the CLI and ACP paths.
The messaging gateway normally rebuilds each turn's history from its stored transcript (the exception is a reused cached agent whose cached history is longer and holds a row not yet persisted) and keeps stamps only on user rows. So on a turn that does not compact, assistant and tool rows replayed from the stored transcript reach the engine's hooks with neither a stamp nor a uid: the session flush skips rows already stored, so nothing stamps them again. Tool results that the replay cleanup synthesizes for interrupted tool calls are the exception: they are stamped afresh.
After a turn that compacts, surviving rows that reach the database insert without a stamp probably receive the insert time, while a row that still carries a valid stamp keeps it (inferred, not traced to the end).
A \texttt{/steer} row inserted mid-turn has no stamp until it is written to the database, and no \texttt{message\_uid} exists at the pin.
From Hermes v0.21.6 (2026-10-08), newly persisted messages carry a durable \texttt{message\_uid}, which the gateway replay keeps on every role; older rows get one only as a later backfill reaches them, and a row not yet written to the database has none.
The gateway part of this reading was then measured for text turns (the run inside a real gateway, below). The CLI and ACP parts, the \texttt{/steer} row and the uid history were not.

\paragraph{Per-variant detail.}
What each variant logged (the unkeyed replace in R6 and R6d, the gateway-shaped variants R7a to R7f with the control R7c2, and one log line in R5b that we did not explain) is in the ancillary file anc/appendix-traces.md, which carries those paragraphs in full.

\paragraph{What the traces do not show.}
The audit's counting was not executed, so ``not comparable'' is not agreement. Cells that describe what the audit would conclude are our reading of its documentation.
For the design's ``writes only the view record'', we checked row counts only; an in-place update of an existing view row would not show in counts.
For the stub traces, whether a real Hermes host produces these shapes is not shown. The gateway run below covers only text turns, \texttt{/retry}, \texttt{/undo}, an outside delivery and restarts; for example, we did not check whether a host restamps a carried row.
In the stub traces, several paths were not run: the gateway path, which keys on the conversation id; tool rows; structured content; editor hosts; and the uid mode \texttt{on}. ``Gateway-shaped'' describes only which rows carry a timestamp. It does not make a variant a run of the gateway path.
A hook call that passes only the session id is untested, not disproven. In our harness it took the cold prototype path for the first turn and then skipped the second. That may come from how the harness pairs the clone with the prototype rather than from the product.
The uid variants wrote no uid bindings, and we did not investigate why; one candidate is that no host database stood behind the uids.
R6 and R6d test one replace shape without keys, and the gateway-shaped variants test a changed reply, with and without a changed user row. We did not trace an edit further back in the view or a merge without keys.
Other releases, and main at \texttt{8678f481}, may behave differently (Section~\ref{sec:system}).

\paragraph{The run inside a real gateway: setup.}
The host and its harness, the scripted model, the plugin install and the settings that were not defaults are in the ancillary file anc/realhost/RESULTS.md (sections 1 and 2).
The host was Hermes Agent 0.21.5 at \texttt{f97608f1}, exported with \texttt{git archive}, under Python 3.11.17. Hermes's own end-to-end harness at that commit (\texttt{tests/e2e/core/delivery/\_fake\_platform.py}, unedited) built a real \texttt{GatewayRunner} in a child process and started it in the normal way. The harness replaces only the platform's wire, with a fake adapter that follows the Telegram profile.
The model was Hermes's scripted loopback provider (\texttt{tests/fakes/fake\_llm\_provider.py}), which we had answer each turn with a unique text. No external model, key or network service was used, and every file was under one scratch folder.
LCM-X v0.30.4, exported from its tag, was installed as a plugin in that Hermes home and selected as the context engine.

\paragraph{What was recorded.}
A recorder loaded in the gateway process wraps the engine's public methods and the construction of each agent. It changes no argument and no result. For every list of rows handed to the engine it records each row's role, a hash and whether a timestamp is present, and the store's row count before and after the call. After each step we also read both databases read-only.
The store was written inside \texttt{engine.ingest}, which the plugin's \texttt{post\_llm\_call} hook callback calls. \texttt{on\_turn\_complete} received the same rows and wrote nothing, in all 69 calls.
The scenario list and our predictions were fixed in a file before each run (anc/realhost/SCENARIOS.md). The first run had six chats; the second added cG; the third had five new chats, cH to cL, and two restarts. The six shared chats gave the same counts in the first two runs (Table~\ref{tab:native}). The table and the counts of Section~\ref{sec:evidence-traces} can be regenerated from the recorded files with anc/realhost/analyze\_native.py. The same script checks occurrences, not texts. It takes the chats from the host's transcript and requires, for each host row, a stored row of the same role, text and timestamp, or the joined row of an outside delivery. The three runs hold 128 host rows, because the six chats of the first run were driven again in the second (Table~\ref{tab:native} lists each chat once). Of the 128, 124 had such a row, and 4 were the outside deliveries of chats cE and cF, one per chat and run, in joined rows. On copies of the stores, the check reported both deletions we tried: the stored row of one re-sent message, which a comparison of texts does not notice, and every stored row of one chat. The outputs of the control runs, with the hashes of the script and of the snapshots and the exit status, are in anc/realhost/selftest/.

\begin{table}[tbp]
\centering
\footnotesize
\caption{Chats driven through a real Hermes 0.21.5 gateway with LCM-X v0.30.4. ``Host'' is the gateway's transcript at the end of the chat, ``store'' the plugin's. A ``linked'' copy is a second stored row for a reply already stored, with no timestamp and a \texttt{possible\_replay\_of} relation to the first. In every chat, every host row had its own stored row or, for an outside delivery, a stored row that joins it to the reply before it.}
\label{tab:native}
\begin{tabular}{@{}P{0.7cm}P{3.8cm}P{3.5cm}P{3.1cm}P{3.6cm}@{}}
\toprule
Chat & Steps & Host & Store & Second copies \\
\midrule
cA & three turns, restart, one turn & 8 rows & 8 rows & none \\
cB & two turns, \texttt{/retry}, one turn & 6 rows; the replaced exchange is deleted & 9 rows; the replaced exchange is kept & 1 linked \\
cC & three turns, \texttt{/undo}, one turn & 8 rows, 2 of them inactive & 10 rows & 2 linked \\
cG & four turns, \texttt{/retry} (second run only) & 8 rows & 13 rows & 3 linked \\
cE & two turns, outside delivery, one turn & 7 rows & 8 rows & 1 linked, and 1 row joining the previous reply and the delivered text \\
cF & three turns, \texttt{/undo}, outside delivery, one turn & 9 rows, 2 of them inactive & 10 rows & 1 linked, and 1 joined row \\
cD & two turns, restart, one turn & 6 rows & 6 rows & none \\
cH & one turn, \texttt{/retry}, one turn (third run) & 4 rows & 6 rows; the replaced exchange is kept & none \\
cI & two turns, \texttt{/undo 2}, one turn (third run) & 6 rows, 4 of them inactive & 6 rows & none \\
cJ & two turns, \texttt{/retry}, \texttt{/retry} (third run) & 4 rows & 10 rows & 2 linked, one at each \texttt{/retry} \\
cK & two turns, \texttt{/retry}, one turn, then twice a restart and one turn (third run) & 10 rows & 20 rows & 8 linked: 1 at the \texttt{/retry}, 3 and 4 at the restarts \\
cL & two turns, then twice a restart and one turn (third run) & 8 rows & 8 rows & none \\
\bottomrule
\end{tabular}
\end{table}

\paragraph{Fresh agents, and the outside delivery.}
The gateway built one agent per chat and kept it for ordinary turns. It built a new one, with a new engine object, in four situations. After \texttt{/retry} and after the outside delivery, its log says that the agent cache was invalidated because the stored message count had changed. \texttt{/undo} evicts the cached agent itself. The fourth is the restart.
The outside delivery was written by Hermes's own \texttt{gateway.mirror.mirror\_to\_session}, called from a second process on the same Hermes home, with the assistant role that the \texttt{send\_message} tool uses.
For the chats of the first run, stub runs made beforehand, with the same views and a process restart in place of the fresh agent, gave the same row counts and the same relations (anc/realhost/stub/).

\paragraph{What the gateway run does not show.}
It has twelve short chats of plain text, on one host build and one platform profile. It has no tool rows, no compaction, no host with message uids, no real platform adapter and no concurrent turns.
The gateway reuses its cached agent when the stored message count is unchanged or unknown. We drove no case of that kind with a changed transcript, and it is the condition under which the stub's losing variants run. This is read from code, not run.

%% file: appD-benchmarks.tex
\section{Benchmark row details and adapter configuration}
\label{app:benchmarks}

\subsection{OmniMemEval row provenance}
\label{app:bench-omni}

Except for BEAM 10M, the OmniMemEval rows of Table~\ref{tab:omnimemeval} ran on 18 October 2026 on LCM-X v0.28.0-rc1, whose executable code the project reports as identical to v0.28.0.
They used harness commit 16264031, local BAAI/bge-small-en-v1.5 embeddings through FastEmbed, and top-$k$ 20.
BEAM 10M ran on 22 October 2026 on v0.28.0 in two harness stages.
Commit cd955c46 ingested 90 sessions, and commit 282be0b8 ingested the remaining 10 sessions of one conversation and ran search, answering and evaluation.
The second stage applied a null-time-anchor fix, and we have not reconstructed which stored state that fix changed.
The evidence releases are \texttt{lcmx-v0.28.0-results-20261018} and \texttt{lcmx-v0.28.0-beam10m-results-20261022} in the project's harness fork.
Answers and judgments requested gpt-4.1-mini-2025-04-14 and gpt-4o-mini-2024-07-18, the models of the upstream setup, through OpenRouter.
The answer receipts resolve to \texttt{openai/gpt-4.1-mini}, which does not establish the dated revision or equivalence to a direct run.

Question counts are 1,540 for LoCoMo (category counts 841, 282, 321 and 96; adversarial excluded), 500 for LongMemEval, and 400 and 200 for BEAM at 100K and 10M.
The PersonaMem-v2 (5,000) and HaluMem (3,467) counts are the sums of the upstream category tables, not counts of completed rows.
LoCoMo's category scores are single-hop 84.30, multi-hop 66.31, temporal 79.75 and open-domain 64.58.
LongMemEval's are single-session user 95.71, assistant 94.64 and preference 96.67, temporal reasoning 85.71, multi-session 75.19 and knowledge update 92.31.
Only BEAM 10M is stated as one run.
The upstream page says PersonaMem-v2 runs are averaged as a general method, but not whether this row was.
The context-token column counts the answer prompt as well as the retrieved context.
The page does not rank entries: the placements we report are derived from its reproduced scores, and it lists separately published reference scores (some higher than LCM-X's on BEAM), which we do not place.
It states that each backend's adapter follows its own product's documentation with no claim of an optimal configuration.

The project used some of these benchmarks in development.
A 470-question LongMemEval-M replay set the full-text anchor default, and a 100-question LongMemEval slice enriched with previously failed questions served as a working test set.
We did not audit the runs for leakage or shortcut reliance, so the rows are not held-out confirmations.
On LoCoMo the harness, not the adapter, prefixes each stored message with its speaker's name.
The ingestion script builds the content as speaker, colon and text, and LCM-X takes its default branch.

\paragraph{Mnemon's published scores.}
Its paper gives 91.7 on LoCoMo, 83.8 on LongMemEval, 64.5 on BEAM 100K, 51.2 on BEAM 10M and 73.3 on HaluMem, graded by gpt-4.1-mini where OmniMemEval uses gpt-4o-mini, with BEAM scored by the official rubric rather than nuggets.
Mnemon~\cite{wang2026mnemon} reports five of these benchmarks with the same named answer model.
Its 14-system comparator list omits LCM-X, and the evaluation protocols differ.
The two sets of numbers are not comparable, and we draw no ranking from them.
The BEAM figures are scored differently.
Mnemon reports differences between its own two graders of 7.5 points on HaluMem and 0.3 on LoCoMo.
We report these shifts descriptively, not as a threshold for any gap.
Mnemon also reports 3.8 thousand context tokens per question, a count that may not be defined as OmniMemEval's is.

\subsection{Adapter configuration}
\label{app:bench-config}

Table~\ref{tab:adapter-config} gives the resolved settings of the two adapter paths.
The adapter builds its engine configuration directly, so every setting it does not pass keeps its code default at v0.28.0.
The OmniMemEval adapter passes its default chunk policy, \texttt{conversational}, to the engine's \texttt{iter\_message\_chunks}.
At v0.28.0-rc1 and v0.28.0, that policy embeds every non-empty user and assistant turn, whatever its length.
The adapter's docstring and one code comment still describe an earlier engine revision that skipped short turns, a rule the engine at the run tags does not apply.
No run record we read lists the embedded turns (ancillary file anc/SOURCES.md, A1 and A2).

\begin{table}[tbp]
\centering
\small
\caption{Resolved configuration of the adapter paths behind the leaderboard rows. Code pointers for every entry: ancillary files anc/SOURCES.md (A1, A2, CF1, GW1) and anc/aml-adapter-defects.md.}
\label{tab:adapter-config}
\begin{tabular}{@{}P{3.4cm}P{4.7cm}P{5.0cm}@{}}
\toprule
Setting & OmniMemEval rows & AML entries (gateway) \\
\midrule
Engine & v0.28.0-rc1; BEAM 10M on v0.28.0 & v0.28.0 (709099b3) \\
Adapter commit & 16264031; BEAM 10M cd955c46, 282be0b8 & 16264031 \\
Gateway & none & 9917c35b (Coding), 533c5956 (Textual) \\
Embedder & bge-small-en-v1.5, FastEmbed, local & the same, from an offline cache \\
Chunk policy & \texttt{conversational} (adapter default): every non-empty user and assistant turn embedded & \texttt{full} (every message embedded) \\
Requested results & top-$k$ 20 & Textual up to 100; Coding 10 \\
Engine result cap & 25 (does not bind at 20) & 25 (binds on Textual only) \\
Session summary & deterministic, first 1,200 characters, depth 0, no source ids, placeholder time & the same \\
Session-scope boost & never fires (probe session id) & the same \\
Recency boost & from store time & the same \\
Rerank, assertions & off (defaults) & off (defaults) \\
Degraded recall & printed to standard error, run not marked & the same \\
Workers & not recorded here & 32 (manifest, Coding Full) vs 16 (public README) \\
\bottomrule
\end{tabular}
\end{table}

\paragraph{Limitations and design choices in the adapter path.}
Reading the code at these commits shows five limitations or design choices (ancillary file anc/aml-adapter-defects.md).
Delivered message lines carry an event time and text but no role.
Recency is computed from the store time of insertion, not the event time.
Session summaries cover only the first 1,200 characters of a session.
The session-scope boost never fires, because the adapter searches as a probe session disjoint from every ingested one; its comment presents this as deliberate.
Finally, the engine caps results at 25.
The Coding gateway formats its own results and asks for 10, so the first and last reach only the Textual entry.
Summaries are also stamped with a placeholder time, which ranks them at reduced weight.
Every summary has an empty source list, so features that walk from a summary to its sources had nothing to walk.
This is inferred from the code, and no run measured the effect of adding lineage.

\subsection{AML Cycle 2 entries}
\label{app:bench-aml}

Both entries ran the v0.28.0 engine (709099b3).
The Coding entry is tagged v0.28.0-coding-r3 (9917c35b) and the Textual entry v0.28.0-aml-textual (533c5956); both tags were created on 19 November 2026, which is not a run date.
The gateway pins the fleet configuration, the FastEmbed bge-small embedder, the \texttt{full} chunk and delivery policies and a top-$k$ cap of 100.
Open-source Methods entries must use text-embedding-v4 and gpt-4o-mini; both LCM-X entries used the local bge-small embedder with no generative model in the memory path, and the project README states that AML acknowledged this disclosed deviation in writing on 6 November 2026, which we do not read as a finding that the embedders are equivalent~\cite{lcmx2026repo,aml2026docs}.
AML's coding benchmark runs 150 software-engineering tasks under relevant and noisy memory conditions, for 300 scored attempts, but the AML pages we read name neither its agent model nor its verifier criteria~\cite{aml2026docs}.

\begin{table}[tbp]
\centering
\small
\caption{AML Cycle 2, Open-source Methods division (labelled Academic in AML's documentation and in the board's page address), as published on the Cycle 2 results page (19 November 2026)~\cite{aml2026cycle2results}. Rows marked $^{d}$ are placements derived from published columns (ties share a place). The Coding run record is in ancillary file anc/aml-coding-r3-manifest.md.}
\label{tab:aml}
\begin{tabular}{@{}llrl@{}}
\toprule
Board / column & Version & LCM-X & Position or reference \\
\midrule
Coding, overall resolved        & v0.28.0-coding-r3 & 60.67 & 4th of 20 (leader 63.33) \\
\quad Relevant history          &                   & 60.00 & new feature 70.59, bug fix 54.55 \\
\quad Noisy history             &                   & 61.33 & joint 3rd$^{d}$ \\
\quad Noisy, new feature        &                   & 64.71 & -- \\
\quad Noisy, bug fix            &                   & 59.60 & column maximum$^{d}$ \\
Textual, overall                & v0.28.0           & 54.49 & 65th of 89 \\
\quad Categories A/B/C/D        &                   & \multicolumn{2}{l}{56.60 / 51.37 / 54.44 / 66.32} \\
\quad Categories E/G/H/Streaming &                  & \multicolumn{2}{l}{33.51 / 55.28 / 65.19 / 46.71} \\
\bottomrule
\end{tabular}
\end{table}

The noisy and relevant Coding scores differ by 1.33 points over the same tasks.
Without per-task outcomes, we cannot tell from these data whether noisy history helped.
AML's resource ratings for the Coding entry (input tokens High, write and search time Medium, total time Fast) are qualitative, not measured latency or cost.
The author's records hold one Full Coding evaluation, seven pre-check Smoke evaluations and one unlabelled evaluation.
The gateway started at 16:49:40 UTC on 20 October 2026 and ran unchanged until the Full evaluation completed at 01:43:32 UTC on 21 October.
``One Full'' was checked against those records only.
AML's run identifiers are not published, at AML's request.
The worker count is unresolved: 32 in the manifest and service wrapper, 16 in the public benchmark README.
The Textual entry's run count is unknown.
AML's standard quota allows at most two Full runs per AML key and track~\cite{aml2026docs}.
The unweighted means of the seven Textual capabilities, of those plus Streaming, of the 25 leaves, and of the leaves plus Streaming are 54.67, 53.68, 50.68 and 50.53; none equals the published 54.49 (ancillary file anc/aml-textual-overall-formula.md).
We use only AML's published aggregates and no per-item AML evaluation data.

\subsection{Project-harness figures}
\label{app:bench-harness}

The project's own harness figures are not comparable with Table~\ref{tab:omnimemeval} (Section~\ref{sec:lessons}).
Each names its public finding note in the project repository~\cite{lcmx2026repo}.

\paragraph{Development notes behind the delivery metric.}
These are the notes that Section~\ref{sec:lessons-delivery} summarises.
In the project's LongMemEval harness, accuracy was 92.4\%, 74.0\% and 52.6\% for the 410, 50 and 19 questions whose answer turns were all, partly or not among the top 25 hits (note F29).
This is a correlation, not an effect.
The gradient repeats. A later run of the same harness gave 94.2\%, 76.1\% and 63.2\% (note F38). A run on the benchmark that the repository calls LongMemEval V2, with another reader, gave 85.8\%, 50.0\% and 0.0\% over the 171 questions whose gold answer phrases can be looked for in the delivered context. That benchmark has no evidence labels, and the note gives no count per group (note F30).
One test intervened, with the restore-and-re-answer design that Shen applies to eviction~\cite{shen2026eviction}. With its pass bar set in advance, it added the gold turns to the reader's prompt for a frozen set of 80 questions. Correct answers rose from 45 to 66: 23 fixed and 2 broken (exact McNemar $p = 1.94\times10^{-5}$; note F33).
A later recount narrowed what that shows. Among the set's 35 wrong answers, the added turns fixed those whose evidence was already complete about as often as those whose evidence was incomplete: 69.2\% and 63.6\% of each group (the note gives no counts). The note reads this as a gain from making the evidence prominent, not from completing it (note F38); the comparison is consistent with that reading but does not isolate it.

\begin{table}[!htbp]
\centering
\small
\caption{Runs cited in Section~\ref{sec:lessons}. ``Note'' is a public finding-note id; ``delivery'' is the evidence-delivery runs (ancillary file anc/evidence-delivery/RUNS.md). A/A$'$ is a pair of runs on identical code. ``Not stated'' means the record does not give the field. Model names are public model identifiers as the notes give them; the dated revision behind each is not established.}
\label{tab:lessons-runs}
\begin{tabular}{@{}lP{2.7cm}P{3.1cm}P{3.1cm}P{2.6cm}@{}}
\toprule
Source & Benchmark (questions) & Build & Answerer / judge & Runs \\
\midrule
delivery & LongMemEval-S, LoCoMo, PersonaMem-v2 dev (196; 233; 1,930) & v0.28.0 and main-branch commit ae042245 & none (no reader or judge) & A/A$'$ and 7 arms (LongMemEval-S); 4 arms each \\
F24, F26 & LongMemEval slice (100) & identical code, commit not stated & gpt-5.6-sol, effort medium / same, effort low & recorded run, rerun, change \\
F26 & LongMemEval (500) & identical code, commit not stated & effort medium / effort low; model not stated & A/A$'$ \\
F29 & LongMemEval (479) & not stated & not stated & not stated \\
F30 & ``LongMemEval V2'', as the repository names it (451; 171 used) & not stated & qwen3.5-9b / the benchmark's scorer & 1, re-analysed \\
F33 & LongMemEval subset (80) & not stated & ``sol'', effort medium / ``sol'', effort low & control and injected arm \\
F38 & LongMemEval (479 of 500) & not stated & not stated & recount of recorded runs \\
F37 & LongMemEval (500) & LCM-X 2edb8fc & gpt-5.6-sol, effort medium / effort low & 1 \\
F46 & LoCoMo (1,986) & LCM-X 543e9ea, a run before F48 & not stated & 1, plus replay \\
F49 & LoCoMo (1,986) & the F48 run & as F48 & 1, plus replay \\
F48 & LoCoMo (1,986) & LCM-X 9d181aa (not on main) & ``sol'', effort not stated / gpt-5.6-sol, effort low & A/A$'$ \\
F60 & LoCoMo (1,986), prose mode on & F48 configuration & gpt-5.6-sol, effort medium / same, effort low & A/A$'$ \\
F61 & LoCoMo (1,986), speaker prefix & F48 configuration & not restated & A/A$'$, ${\sim}$110\,h apart \\
\bottomrule
\end{tabular}
\end{table}
On the 500-question LongMemEval harness, build 2edb8fc (note F37, answered by gpt-5.6-sol at medium reasoning effort, with the judge given only as low effort) scored 455 against 444 for an earlier recorded run and 442 for an identical-code repeat of that earlier code, with exact McNemar $p = 0.061$ and $0.053$ as the note reports them, unadjusted and treating questions as independent; the note records the gain as not confirmed.
On the 1,986-question LoCoMo harness, which includes the adversarial category, the declared configuration scored 54.63\% and 53.88\% in an identical-code pair (F48).
The full-text prose arm (F60: 54.03\% and 54.38\%) and the speaker-prefix arm (F61: 67.42\% and 67.72\%, arms about 110 hours apart) were compared only with F48's earlier figure of 54.6\%.
So both contrasts are uncontrolled and we draw no conclusion from them.
In one 60-question comparison (M12), three arms with the project's memory answered 40, 38 and 40 questions against 38 for one shared control without it (exact McNemar $p = 0.727$, $1.000$ and $0.774$ as the note reports them, unadjusted).
That small comparison did not detect an accuracy difference and does not show equivalence.
For latency the note pairs the third memory arm (P4-valslice, the configuration it kept) with the same control (P1-vanilla): a mean of 200.1\,s per question against 256.4\,s, a paired difference of 56.3\,s with a 95\% interval of 32.4 to 80.1\,s as the note reports it, within that one pair of runs.
The note names neither build nor model, does not state how the interval was computed, and states no repeat.

%% file: appE-audit.tex
\section{The v0.30.4 storage audit: counts}
\label{app:audit-rerun}

Table~\ref{tab:audit-rerun} gives the coverage counts of the counted rerun behind Section~\ref{sec:evidence-audit}; its results are in Table~\ref{tab:audit-result}.

\begin{table}[tbp]
\centering
\footnotesize
\setlength{\tabcolsep}{4pt}
\caption{Coverage of the v0.30.4 storage audit, counted rerun of 4 December 2026, against the audit's floors; the results are in Table~\ref{tab:audit-result}. ``Floor'' is the audit's coverage floor. ``Turns'' is the audit's count; the driver made 938 prompt calls on each arm. A first run, begun on 3 December 2026, did not reach the compaction floor and is not shown. The first run, the positive controls and the hand-checked rows are in the ancillary file anc/audit-v0.30.4/RESULTS.md.}
\label{tab:audit-rerun}
\begin{tabular}{@{}lrrr@{}}
\toprule
 & Floor & v0.30.4 & v0.30.3 \\
\midrule
Turns & 200 & 938 & 939 \\
Compactions & 20 & 70 & 68 \\
Compaction passes that published no summary & -- & 18 & 7 \\
Compactions followed by a restart & 5 & 44 & 47 \\
Restarts (cold, warm) & 10 (5, 5) & 12 (6, 6) & 12 (6, 6) \\
Tool calls & 50 & 229 & 264 \\
Tool-call repeats & 10 & 111 & 133 \\
Delegated children & 10 & 12 & 12 \\
Undo-and-resend & 10 & 12 & 12 \\
Host entry points & 2 & 2 & 2 \\
\bottomrule
\end{tabular}
\end{table}

\begin{table}[tbp]
\centering
\footnotesize
\caption{The five failing pairs of the counted rerun. They were found from the host's database alone, as every displayed user row that ends in the host's to-do snapshot, and then looked up in the driver's log and in the store. The literal comparison counts each as one missing row (the host's row) and one silent extra copy (the stored paste); the comparison with what was sent counts one prompt, stored once.}
\label{tab:audit-pairs}
\begin{tabular}{@{}lrrrrr@{}}
\toprule
 & v0.30.4 & v0.30.4 & v0.30.4 & v0.30.3 & v0.30.3 \\
\midrule
Characters in the paste & 26,772 & 26,763 & 26,831 & 26,763 & 26,831 \\
Times the driver sent it & 1 & 1 & 1 & 1 & 1 \\
Host rows that hold it & 1 & 1 & 1 & 1 & 1 \\
Host row is the paste plus the snapshot & yes & yes & yes & yes & yes \\
Stored rows of the paste & 1 & 1 & 1 & 1 & 1 \\
Stored row has the host row's timestamp & yes & yes & yes & yes & yes \\
Stored rows of the paste plus the snapshot & 0 & 0 & 0 & 0 & 0 \\
\bottomrule
\end{tabular}
\end{table}